%% file: main.tex
\documentclass[]{bytedance}
\usepackage[toc,page,header]{appendix}

\usepackage{minitoc}
\usepackage{amsfonts}
\usepackage{amssymb}
\usepackage{tabularx}
\usepackage{listings}
\usepackage{xcolor}
\usepackage{cancel}

\usepackage{tabulary,multirow,xspace}
\usepackage{fixmath,mathtools,nicefrac,mmstyle}
\usepackage{subcaption}
\usepackage{caption}
\usepackage{wrapfig} 
\usepackage[misc]{ifsym} 
\usepackage{colortbl}

\usepackage{wrapfig}
\usepackage{multicol}
\usepackage[most]{tcolorbox}
\usepackage{pifont}

\usepackage{graphicx}
\usepackage[export]{adjustbox}
\usepackage{booktabs}
\usepackage{afterpage}

\definecolor{codegreen}{rgb}{0,0.6,0}
\definecolor{codegray}{rgb}{0.5,0.5,0.5}
\definecolor{codepurple}{rgb}{0.58,0,0.82}
\definecolor{backcolour}{rgb}{0.95,0.95,0.92}
\definecolor{boxblue}{RGB}{57,89,163}
\definecolor{boxbluebg}{RGB}{230,237,250} 
\definecolor{myblue}{RGB}{210, 225, 255}

\lstdefinestyle{mystyle}{
    backgroundcolor=\color{backcolour},   
    commentstyle=\color{codegreen},
    keywordstyle=\color{magenta},
    numberstyle=\tiny\color{codegray},
    stringstyle=\color{codepurple},
    basicstyle=\ttfamily\footnotesize,
    breakatwhitespace=false,         
    breaklines=true,                 
    captionpos=b,                    
    keepspaces=true,                 
    numbers=none,                    
    numbersep=5pt,                  
    showspaces=false,                
    showstringspaces=false,
    showtabs=false,                  
    tabsize=2
}
\definecolor{mygray1}{gray}{.95}
\definecolor{mygray2}{gray}{.9}
\definecolor{mygray3}{gray}{.95}
\usepackage{pifont}

\newlength\savewidth
\newcolumntype{x}[1]{>{\centering\arraybackslash}p{#1pt}}

\newcommand{\app}{\raise.17ex\hbox{$\scriptstyle\sim$}}

\renewcommand{\emph}[1]{\textit{#1}}

\makeatletter
\newcommand{\ImmediateCaptions}{%
    \let\caption@setfloatcapt\@firstofone
}
\makeatother

\newcommand{\ours}{DreamLite2\xspace}

\usepackage{xcolor}
\input{macros}

\usepackage{listings}

\definecolor{commentgreen}{rgb}{0.1, 0.4, 0.1}
\definecolor{keywordblue}{rgb}{0.1, 0.1, 0.7}
\definecolor{stringred}{rgb}{0.7, 0.1, 0.1}

\lstdefinestyle{mystyle}{
    commentstyle=\color{commentgreen},
    keywordstyle=\color{keywordblue},   
    stringstyle=\color{stringred},
    basicstyle=\ttfamily\scriptsize, 
    breaklines=true,
    keepspaces=true,
    showstringspaces=false,
    frame=none,                     
    language=Python, 
}

\title{
    DreamLite2: Efficient On-Device Image Generation and Editing with Hybrid Diffusion Transformer
}

\author[1,2]{Haoxiang Rao\textsuperscript{*}}
\author[3]{Kailai Feng\textsuperscript{*}}
\author[1]{Yuxiang Wei\textsuperscript{\ensuremath{\dagger}}}
\author[1]{Bo Chen}
\author[1]{Yang Pan} 
\author[1]{\protect\\ Wei Zhou}
\author[1]{Chun Liu}
\author[2]{Xiaoming Li}
\author[2]{Fang Zhao}
\author[2]{\protect\\ Caifeng Shan\textsuperscript{\ensuremath{\dagger}}}
\author[3]{Jagmohan Chauhan}
\author[1]{Yuan Gao\textsuperscript{\ensuremath{\dagger}}}
\author[1]{Daniel K. Du}

\affiliation[1]{ByteDance}
\affiliation[2]{Nanjing University}
\affiliation[3]{University College London}

\abstract{
Despite recent progress in on-device image generation, supporting diverse generation and editing tasks while maintaining high visual quality remains challenging.
We introduce \textbf{DreamLite2}, a compact Diffusion Transformer (DiT) that unifies text-to-image generation with instruction-guided single- and multi-image editing on mobile devices.
DreamLite2 features a 0.39B-parameter hybrid DiT backbone that combines linear and full attention to balance computational efficiency and visual modeling capacity.
A lightweight module further downsamples VAE latents to reduce per-step computation, yielding an overall spatial downsampling factor of $32\times$ relative to the input image.
For training, we first adopt progressive omni pretraining followed by supervised fine-tuning to establish complementary generation and editing capabilities.
Task-specific post-training then refines a generation expert through on-policy distillation (OPD) from a strong server-side teacher and an editing expert through reinforcement learning.
Their complementary capabilities are consolidated into a unified compact model through task-routed multi-teacher OPD.
Finally, a two-stage step-distillation pipeline enables four-step, $1024 \times 1024$ image generation and editing in under 3 seconds on an iPhone 17 Pro.
Experiments show that DreamLite2 outperforms existing on-device models, delivering high-quality, versatile image generation and editing under mobile resource constraints.
}

\date{December 8, 2026}
\checkdata[Project Page]{\url{https://echrao.github.io/DreamLite2/}}

\begin{document}
\maketitle

\begingroup
\renewcommand{\thefootnote}{\fnsymbol{footnote}}
\footnotetext[1]{Equal contribution.}
\footnotetext[2]{Corresponding authors.}
\endgroup

\input{sec/1_intro}
\input{sec/2_related}

\input{sec/3_preliminary}
\input{sec/4_method}

\input{sec/5_exp}
\input{sec/6_con}

\clearpage

\bibliographystyle{plainnat}
\bibliography{main}

\end{document}

%% file: macros.tex
\usepackage{graphicx}
\usepackage{amssymb}
\usepackage{pifont}
\usepackage{floatrow}
\usepackage{amsmath} 
\usepackage{float}
\usepackage{wrapfig}
\usepackage{multirow}
\usepackage{tcolorbox}
\tcbuselibrary{breakable, skins, raster}
\usepackage{listings}

%% file: sec/1_intro.tex
\section{Introduction}
\label{sec:intro}

Recent advances in large-scale diffusion models have motivated the development of compact generative models for mobile devices.
For example, SnapGen~\cite{chen2025snapgen} and DreamLite~\cite{feng2026dreamlite} leverage lightweight U-Net architectures for efficient on-device image generation, while Mobile-O~\cite{shaker2026mobile} and SnapGen++~\cite{hu2026snapgen++} explore efficient Diffusion Transformer (DiT) architectures, broadening the design space for mobile generative models.
Together, these efforts have advanced efficient image generation on mobile devices.

Despite this progress, existing on-device generative models remain limited in task versatility and face quality-efficiency trade-offs.
For example, SnapGen~\cite{chen2025snapgen} and SnapGen++~\cite{hu2026snapgen++} focus exclusively on text-to-image generation.
DreamLite~\cite{feng2026dreamlite} extends support to image editing, but is limited to a single input image and a fixed output resolution.
Beyond task coverage, preserving visual quality under tight computational and memory budgets remains challenging.
As shown in Fig.~\ref{fig:t2i}, existing on-device models usually exhibit limitations in visual fidelity and instruction adherence.

\begin{figure*}[t]
    \centering
    \includegraphics[width=\linewidth]{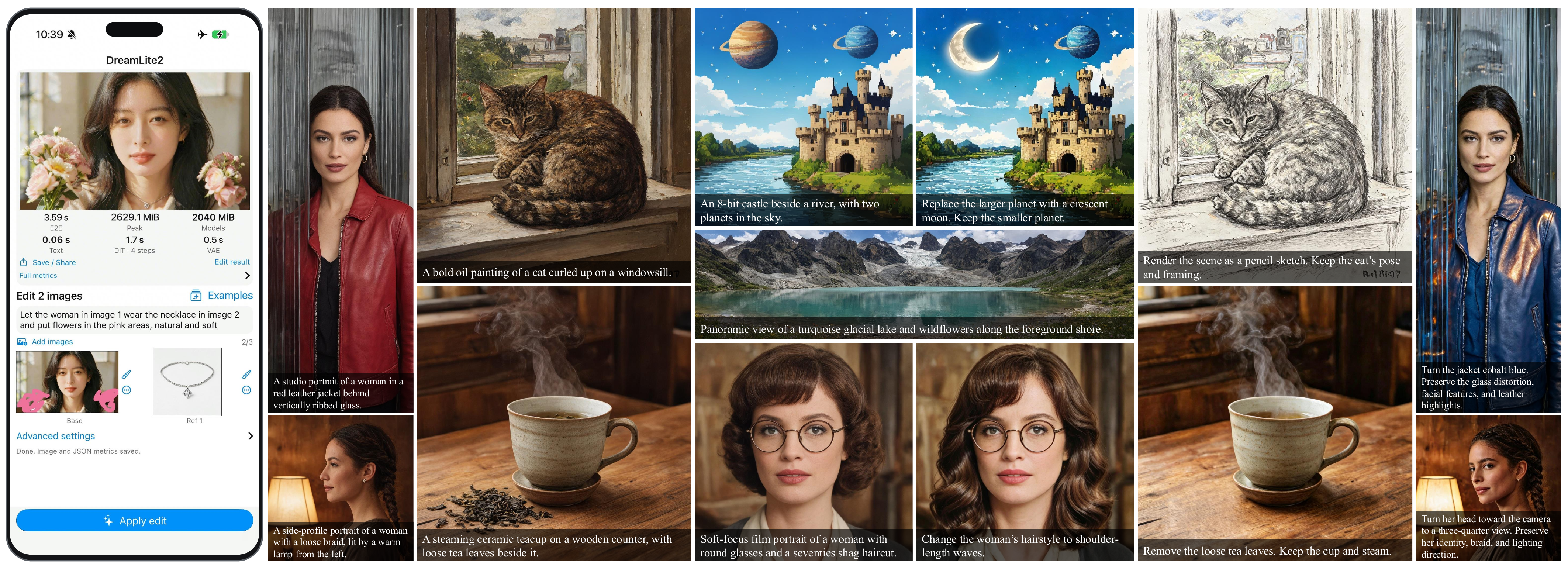}\par
    \captionsetup{hypcap=false,skip=2.5pt}

    \captionof{figure}{Image generation and editing with DreamLite2, our \emph{0.39B}-parameter unified Diffusion Transformer.
    The left panel demonstrates interactive, instruction-guided multi-image editing at \(1024_{\mathrm{px}}\) directly on a mobile device.
    The right panel showcases text-to-image generation examples on the left and their instruction-guided edits on the right, with a $512\times2048$-pixel panoramic landscape in the center.}
    
    \label{fig1}
\end{figure*}

To address these challenges, we introduce DreamLite2, a compact Diffusion Transformer (DiT) that unifies high-quality text-to-image generation with instruction-guided single- and multi-image editing on mobile devices.
DreamLite2 integrates a lightweight TAEF2~\cite{bohan2026taef2} image autoencoder, a Qwen3.5-0.8B~\cite{qwen35blog} text encoder, and a tailored 0.39B-parameter hybrid DiT backbone.
A lightweight latent downsampling module is first introduced to reduce visual sequence length before DiT processing, yielding an overall spatial downsampling factor of $32\times$ relative to the input image.
To balance efficiency and visual quality, the DiT adopts a hybrid attention layout, replacing full attention with linear attention~\cite{katharopoulos2020transformers} in the 16 intermediate blocks.
For multi-image conditioning, target and reference image tokens are concatenated into a joint sequence, with 3D-RoPE~\cite{su2024roformer,labs2025flux} distinguishing image sources and encoding spatial positions within the attention modules.


For model training, we adopt a progressive multi-task curriculum to jointly develop generation and editing capabilities.
Starting with low-resolution text-to-image pretraining, we progressively introduce single- and multi-image editing, followed by joint training across resolutions to retain lower-resolution capabilities while improving high-resolution synthesis.
Supervised fine-tuning (SFT) on carefully filtered and high-quality synthetic generation and editing data further improves image aesthetics and instruction adherence.
From the shared SFT model, we develop two experts through task-specific supervision: the generation expert learns from a strong server-side teacher through on-policy distillation (OPD), while the editing expert is optimized through reward feedback learning to improve editing instruction adherence.
Finally, task-routed multi-teacher OPD consolidates both experts' capabilities into a single compact student, enabling high-quality generation and editing within a unified model.

For efficient mobile deployment, we adopt a two-stage step-distillation pipeline: on-policy step distillation reduces sampling from 20 steps to four, followed by DMD2 refinement to improve structural coherence and fine-grained detail through distribution matching.
With four-step inference, DreamLite2 performs $1024 \times 1024$ image generation and editing in under 3 seconds on an iPhone 17 Pro.
Experiments across text-to-image generation and single- and multi-image editing show that DreamLite2 improves visual quality and instruction adherence over existing on-device baselines.
Our contributions are summarized as follows:




\begin{itemize}
    \item We introduce DreamLite2, a compact model that unifies text-to-image generation and instruction-guided single- and multi-image editing, enabling $1024 \times 1024$ generation and editing in under 3 seconds on mobile devices.

    \item We design a 0.39B-parameter hybrid DiT backbone that combines lightweight downsampling and upsampling wings with full and linear attention, reducing computation costs while preserving visual modeling capacity.


    \item We develop a task-specialized training strategy that enhances generation and editing experts through OPD and reward optimization, respectively, and consolidates their capabilities into a unified model. Two-stage step distillation further enables high-quality four-step inference.
    
\end{itemize}

%% file: sec/2_related.tex
\section{Related Work}
\label{sec:related_work}

\noindent\textbf{Efficient Diffusion Models.}
Diffusion models~\cite{seedream2025seedream,gao2025seedance,wang2025seededit,yu2026pixeldit,hu2026exploring} have achieved remarkable success in visual content creation, enabling a broad range of creative applications~\cite{wei2023elite,li2025enhanced,feng2026vitaglyph,rao2026one}.
Recent studies further improve diffusion efficiency mainly through few-step distillation, efficient architectural design and pruning or computation reuse. 
Consistency Models~\cite{pmlr-v202-song23a,luo2023latent,lu2025simplifying}, DMD~\cite{yin2024one,yin2024improved}, SDXL-Lightning~\cite{lin2024sdxl} and SANA-Sprint~\cite{chen2025sana} reduce sampling cost through one-step or few-step distillation. 
PixArt-$\Sigma$~\cite{chen2024pixart}, SANA~\cite{xie2025sana} and EDiT~\cite{becker2025edit} lower per-step complexity using compressed or linear attention and more efficient diffusion architectures.
Complementary approaches~\cite{guo2025mosaicdiff,zhao2026dydit++,ma2024learning,zhao2025dynamic} such as ToCa~\cite{zou2025accelerating}, DiP-GO~\cite{zhu2024dip}, ToPi~\cite{lin2026token} and ElasticDiT~\cite{du2026elasticdit} further remove redundant computation through token reuse, structural pruning and adaptive computation.
DreamLite2 primarily combines step distillation with efficient architecture design to achieve high performance.

\noindent\textbf{On-Device Generative Models.}
Recent works~\cite{xie2025sana,shaker2026mobile,chen2026juzhou} have made diffusion-based generation increasingly practical on mobile and edge devices through architecture compression, distillation and hardware-aware optimization. 
SnapFusion~\cite{li2023snapfusion}, MobileDiffusion~\cite{zhao2024mobilediffusion}, BK-SDM~\cite{kim2024bk}, and EdgeFusion~\cite{castells2024edgefusion} compress and distill U-Net-based diffusion models for efficient on-device generation. 
SnapGen~\cite{chen2025snapgen} further enables high-resolution mobile synthesis with a compact architecture and tailored training recipe. 
More recent works such as SnapGen++~\cite{hu2026snapgen++}, NanoFLUX~\cite{chavhan2026nanoflux}, EdgeDiT~\cite{kodavanti2026edgedit}, and Looped-DiT~\cite{chng2026looped} explore compact diffusion transformers, structural compression, token reduction and hardware-aware designs for mobile and edge deployment~\cite{lee2024koala,duan2026moebius,deng2026blazeedit}.
Beyond text-to-image generation, Mobile-O~\cite{shaker2026mobile} unifies visual understanding and generation on-device, while DreamLite~\cite{feng2026dreamlite} extends compact mobile diffusion to unified text-to-image generation and instruction-based image editing.
However, existing on-device generative models remain limited in task versatility and facial realism.
DreamLite2 extends support to multi-image editing while maintaining high visual fidelity, instruction adherence, and the natural appearance of generated faces.

\noindent\textbf{On-Policy Distillation.}
On-policy distillation (OPD) transfers teacher capabilities by supervising a student on states encountered along its own sampling trajectories.
Recent methods~\cite{fang2026flow,li2026diffusionopd,zhou2026danceopd,lin2026pe,lin2026dreopd} consolidate task-specialized generative capabilities through trajectory-level or local velocity supervision, such as Flow-OPD~\cite{fang2026flow}, DiffusionOPD~\cite{li2026diffusionopd} and DanceOPD~\cite{zhou2026danceopd}.
Further works such as STEP-OPD~\cite{wei2026step} and FocusOPD~\cite{lin2026focusopd} improves capability transfer through extrapolated teacher targets and intermediate representation alignment.
%
%
Any-OPD~\cite{fu2026any} formulates heterogeneous on-policy distillation for flow-matching generators, while Poly-OPD~\cite{fu2026poly} consolidates complementary capabilities from heterogeneous teachers into a single compact student.
PrefixOPD~\cite{chow2026rethinking} further investigates OPD transfer mechanisms across tasks and improves distillation efficiency by aligning supervision with task-specific trajectory dynamics.

%% file: sec/3_preliminary.tex
\section{Preliminaries}

\subsection{Flow Matching}
Flow matching~\cite{lipman2023flow} is a generative modeling approach that trains a time-dependent velocity field to transport samples between noise and data distributions.
For efficient image generation, the flow can be modeled in the compact latent space of an autoencoder~\cite{rombach2022high} rather than directly in pixel space.
The encoder $\mathcal{E}$ maps an image $x$ to a clean latent representation $z_0=\mathcal{E}(x)$, while the decoder $\mathcal{D}$ reconstructs images from latents.
During training, Gaussian noise $\epsilon\sim\mathcal{N}(0,I)$ and a time variable $t\sim p(t)$, with $t\in[0,1]$, are sampled to construct the intermediate latent $z_t=(1-t)z_0+t\epsilon$.
A conditional velocity network $v_\theta(z_t,t,c)$ is trained to predict the target velocity, where $\theta$ denotes the learnable parameters and $c$ denotes conditioning information, such as text prompts and reference images.
The training objective is formulated as:
\begin{equation}
    \mathcal{L}_{\mathrm{FM}}
    =
    \mathbb{E}_{(z_0,c)\sim p_{\mathrm{data}},\,\epsilon,\,t\sim p(t)}
    \left[
        \left\|
        v_\theta(z_t,t,c)-u_t
        \right\|_2^2
    \right],
    \label{eq:fm_loss}
\end{equation}
where $u_t=\frac{\mathrm{d}z_t}{\mathrm{d}t}=\epsilon-z_0$ denotes the target velocity along the linear interpolation path, and $p_{\mathrm{data}}$ denotes the joint distribution of clean latents and their associated conditions.

\subsection{Linear Attention}
Standard softmax attention computes pairwise interactions between tokens, leading to quadratic computational complexity with respect to sequence length.
For a single attention head, let $Q,K \in \mathbb{R}^{N\times d_k}$ and $V \in \mathbb{R}^{N\times d_v}$ denote the query, key, and value matrices, respectively, where $N$ is the number of tokens.
The attention output is given by $O = \operatorname{softmax} \left( \frac{QK^\top}{\sqrt{d_k}} \right)V$.
Linear attention~\cite{katharopoulos2020transformers} instead uses a kernel-based similarity of the form $\phi(q)\phi(k)^\top$, where $\phi$ is a non-negative feature map.
Using row-vector notation for individual queries, keys, and values, the output for the $i$-th query can be written as:
\begin{equation}
\small
    O_i
    =
    \frac{\sum_{j=1}^{N}\phi(Q_i)\phi(K_j)^\top V_j}
         {\sum_{j=1}^{N}\phi(Q_i)\phi(K_j)^\top}
    =
    \frac{\phi(Q_i)\left(\sum_{j=1}^{N}\phi(K_j)^\top V_j\right)}
         {\phi(Q_i)\left(\sum_{j=1}^{N}\phi(K_j)^\top\right)}.
    \label{eq:linear_attention}
\end{equation}
The second form follows from the associativity of matrix multiplication.
In particular, the shared statistics
\begin{equation}
    S = \sum_{j=1}^{N}\phi(K_j)^\top V_j,
    \qquad
    r = \sum_{j=1}^{N}\phi(K_j)^\top
    \label{eq:linear_attention_stats}
\end{equation}
can be computed once and reused across all queries, avoiding explicit construction of an $N\times N$ attention matrix.
For fixed feature and value dimensions, this formulation has linear computational and memory complexity with respect to $N$.
A commonly used variant in efficient vision models is ReLU linear attention~\cite{xie2025sana,cai2023efficientvit}, which uses the element-wise feature map $\phi(x)=\operatorname{ReLU}(x)$.

%% file: sec/4_method.tex
\section{Method}

This section presents DreamLite2, a compact DiT for unified image generation and image editing on mobile devices.
We first introduce its tailored model architecture (Sec.~\ref{sec:method_arch}), then describe the training recipe (Sec.~\ref{sec:method_training}) and few-step distillation for efficient on-device inference (Sec.~\ref{sec:method_inference}).

\subsection{Efficient Model Architecture}
\label{sec:method_arch}

As illustrated in Figure~\ref{fig:framework}, DreamLite2 adopts a latent-space generative framework, where the denoising process operates on compact image latents, reducing the computational cost.
It consists of three complementary components: a tiny image autoencoder that maps images to and from the latent space, a lightweight text encoder that provides semantic conditioning, and a compact hybrid DiT backbone that models the conditional generation process.

\subsubsection{Lightweight VAE and Text Encoder}
We adopt TAEF2~\cite{bohan2026taef2}, a lightweight image autoencoder distilled from the FLUX.2 VAE~\cite{flux2025}, for efficient image encoding and decoding.
It maps images to $32$-channel latents with an $8\times$ spatial downsampling factor, providing high-quality reconstruction with only 2.68M parameters.
For textual conditioning, we employ pretrained Qwen3.5-0.8B~\cite{qwen35blog} to extract semantic representations from input prompts.
Following Qwen-Image~\cite{wu2025qwen}, task-specific instruction prefixes are prepended to guide prompt interpretation for generation and editing.
Hidden states from the last layer are used as text features and injected into the DiT.

\subsubsection{Hybrid Diffusion Transformer}
Although the autoencoder reduces spatial resolution, high-resolution generation and multi-image editing still produce long visual token sequences, making conventional full-attention DiT backbones costly for mobile deployment.
We therefore design a 0.39B-parameter hybrid DiT backbone that combines further spatial compression with a mixture of full and linear attention blocks.

\noindent\textbf{Spatial Compression and Reconstruction.}
We introduce lightweight convolutional downsampling and upsampling wings around the Transformer to reduce per-step computational cost.
The downsampling wing combines ConvNeXt blocks~\cite{liu2022convnet} with two stride-2 convolutions, reducing each spatial dimension of the $8\times$-downsampled autoencoder latents by an additional factor of four.
For an image of size $H\times W$, this yields a compact feature grid of size $\frac{H}{32}\times\frac{W}{32}$.
The compressed features are flattened into a token sequence and fed into the Transformer for processing.
The resulting target tokens are reshaped into a spatial feature grid and passed to the upsampling wing, which restores the target latent resolution for velocity prediction.

\begin{figure*}[t]
    \centering
    \includegraphics[width=\textwidth]{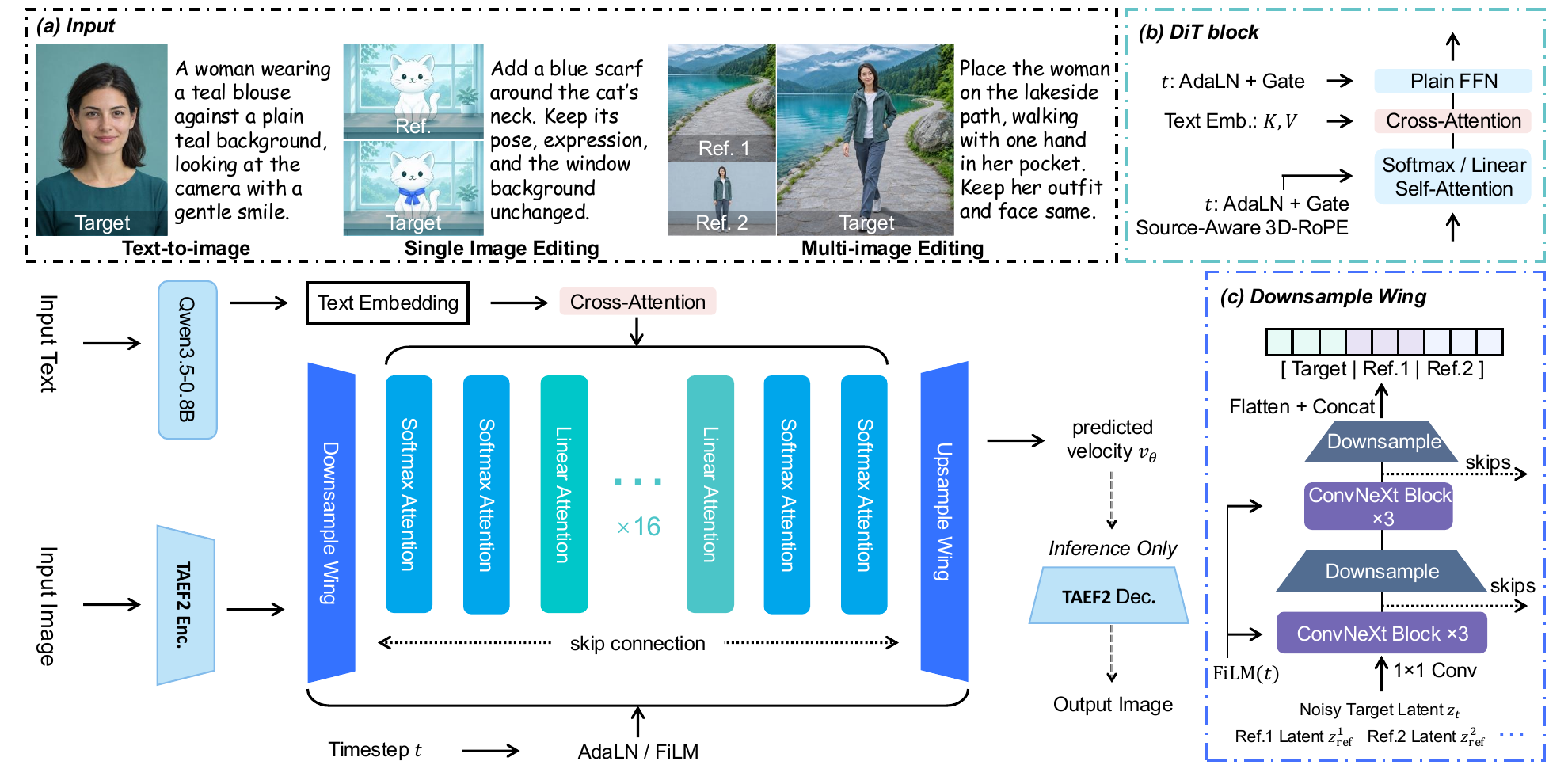}
    \caption{
        Overview of \ours.
        (a) Example inputs for text-to-image generation, single-image editing, and multi-image editing.
        (b) DiT block with source-aware 3D-RoPE that encodes image-source identities and spatial positions.
        (c) Downsampling wing comprising ConvNeXt blocks and downsampling layers to extract compressed target and reference features for token packing.
    }
    \label{fig:framework}
\end{figure*}

\noindent\textbf{Hybrid Attention Blocks.}
The Transformer consists of 20 blocks, each comprising visual self-attention, text cross-attention, and a feed-forward network, as illustrated in Figure~\ref{fig:framework}.
To retain the modeling capacity of full attention while limiting its computational cost, we use linear attention~\cite{katharopoulos2020transformers,xie2025sana} in the 16 intermediate blocks and retain full attention in the first two and last two blocks.
Textual conditioning is handled separately through cross-attention rather than the joint text-image self-attention adopted in MM-DiT architectures~\cite{flux2023,wu2025qwen}, avoiding the additional self-attention cost of including text tokens in the visual sequence.
Together, the hybrid attention layout and separate text-conditioning pathway balance visual modeling capacity, semantic conditioning, and computational efficiency.

\subsubsection{Unified Multi-Image Conditioning}
\label{sec:multi_image_conditioning}

DreamLite2 uses a shared conditioning interface to support generation and editing with a variable number of references.

\noindent\textbf{Target and Reference Token Packing.}
We adopt token-based image conditioning, packing the noisy target and clean reference images into a joint visual sequence.
Given a target latent $z_t$ and $R$ reference latents $\{z_{\mathrm{ref}}^{(r)}\}_{r=1}^{R}$, the shared downsampling wing extracts features that are flattened and concatenated as
{
\setlength{\abovedisplayskip}{4pt}
\setlength{\belowdisplayskip}{4pt}
\setlength{\abovedisplayshortskip}{0pt}
\setlength{\belowdisplayshortskip}{4pt}
\begin{equation}
    h =
    \operatorname{Concat}
    \left(
        h_{\mathrm{tgt}},
        h_{\mathrm{ref}}^{(1)},
        \ldots,
        h_{\mathrm{ref}}^{(R)}
    \right),
    \label{eq:multi_image_tokens}
\end{equation}
}%
where $h_{\mathrm{tgt}}$ and $h_{\mathrm{ref}}^{(r)}$ denote target and reference token sequences, respectively.
The hybrid Transformer processes the packed sequence, with $R=0$, $R=1$, and $R>1$ corresponding to text-to-image generation, single-image editing, and multi-image editing, respectively.

\noindent\textbf{Source-Aware Positional Encoding.}
To distinguish image sources and spatial positions within the packed sequence, we apply three-dimensional rotary positional embeddings (3D-RoPE) in both full and linear attention.
Each token is assigned a coordinate $(s_i,y_i,x_i)$, where $s_i$ identifies its source image and $(y_i,x_i)$ denotes its spatial position.
In linear attention, rotary transformations can introduce signed values into the normalization term.
Following SANA-Video~\cite{chen2026sana}, we therefore apply RoPE only to the numerator and leave the denominator unrotated, preserving position-dependent interactions while avoiding signed cancellation in normalization.
Specifically, we adopt the positive feature map $\phi(u)=\operatorname{ELU}(u)+1$~\cite{katharopoulos2020transformers}.
For a single attention head, the resulting computation is
{
\setlength{\abovedisplayskip}{4pt}
\setlength{\belowdisplayskip}{4pt}
\setlength{\abovedisplayshortskip}{0pt}
\setlength{\belowdisplayshortskip}{4pt}
\begin{equation}
\begin{aligned}
    \widetilde{q}_i
    &= \operatorname{RoPE}_i\!\left(\phi(q_i)\right),
    \qquad
    \widetilde{k}_j
    = \operatorname{RoPE}_j\!\left(\phi(k_j)\right),
    \\
    o_i
    &=
    \frac{
        \widetilde{q}_i
        \left(
            \sum_{j=1}^{N}\widetilde{k}_j^\top v_j
        \right)
    }{
        \max\!\left\{
            \phi(q_i)
            \left(
                \sum_{j=1}^{N}\phi(k_j)^\top
            \right),
            \delta
        \right\}
    },
\end{aligned}
\label{eq:rotary_linear_attention}
\end{equation}
}%
where $q_i$, $k_j$, and $v_j$ denote query, key, and value row vectors, respectively, $N$ is the total number of visual tokens, and $\operatorname{RoPE}_i$ is the rotary transformation associated with $(s_i,y_i,x_i)$.
For numerical stability, we set $\delta=10^{-6}$ and compute the linear-attention core in FP32.

\subsection{Training Recipe}
\label{sec:method_training}

We train DreamLite2 using the flow-matching objective~\cite{lipman2023flow}.
To accommodate diverse generation and editing tasks within a compact model, we first establish foundational capabilities through a progressive multi-task curriculum, followed by supervised fine-tuning and task-specialized post-training.
The resulting generation and editing experts are then consolidated into a unified student through multi-teacher on-policy distillation.

\subsubsection{Progressive Omni Pre-Training}
\label{sec:progressive_pretraining}

During pretraining, we adopt a three-stage curriculum that progressively increases image resolution and introduces more complex conditioning tasks.

\noindent\textbf{Stage 1: T2I Pretraining at \(256_{\mathrm{px}}\).}
We begin with text-to-image pretraining at \(256_{\mathrm{px}}\) to establish text--image alignment and visual priors for object structure and spatial composition.
This low-resolution setting enables efficient learning across diverse concepts and styles.

\noindent\textbf{Stage 2: T2I and TI2I Pretraining at \(512_{\mathrm{px}}\).}
We continue T2I training at \(512_{\mathrm{px}}\) to adapt the model to the higher resolution and improve fine-grained detail synthesis.
Editing data is then introduced progressively, beginning with single-image editing and extending to multi-image editing. By the end of this stage, we sample T2I, single-image editing, and multi-image editing examples in a $6:3:1$ ratio.
This progression allows the model to learn reference-conditioned synthesis before handling more complex inputs.



\noindent\textbf{Stage 3: Omni Pretraining up to \(1024_{\mathrm{px}}\).}
The final stage jointly trains generation and editing at resolutions sampled from \(512_{\mathrm{px}}\) to \(1024_{\mathrm{px}}\).
We sample \(1024_{\mathrm{px}}\) and \(512_{\mathrm{px}}\) images in an \(8:2\) ratio and use aspect-ratio buckets to accommodate images of different shapes.
Across these stages, timesteps are sampled from a logit-normal distribution following Stable Diffusion 3~\cite{esser2024scaling}.
We additionally apply timestep shifting~\cite{flux2023} to adapt the noise schedule to the visual sequence length.
Together, these stages establish a unified foundation for generation and editing across resolutions, preparing the model for subsequent task-specialized post-training.

\begin{figure*}[t]
  \centering
  \includegraphics[width=\textwidth]{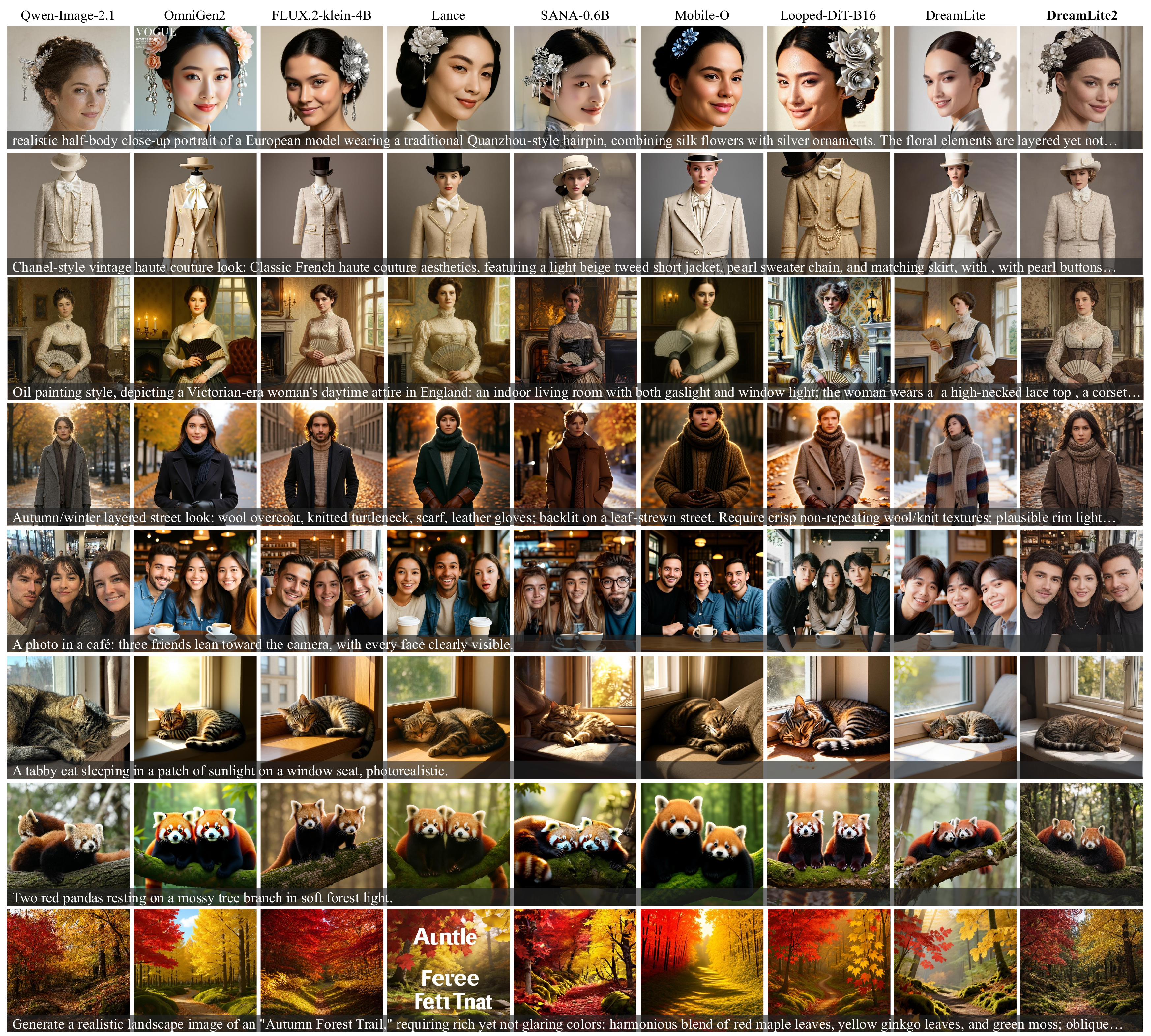}
  \captionsetup{skip=4pt}
  \caption{Qualitative comparison of text-to-image generation results. Prompts are shown below the images.}
  \label{fig:t2i}
\end{figure*}

\subsubsection{Task-Specialized Post-Training}
\label{sec:expert_post_training}

Following joint pretraining, we refine the model on high-quality data and then develop separate generation and editing experts using task-specific training schemes.

\noindent\textbf{Supervised Fine-Tuning.}
We jointly fine-tune the pretrained model on carefully filtered SFT data and high-quality synthetic data for generation and editing.
This stage improves image aesthetics and instruction adherence, providing a shared initialization for subsequent generation and editing experts.

\noindent\textbf{Generation Expert Distillation.}
To improve the generation quality of our compact mobile model, we leverage a strong server-side teacher through on-policy distillation (OPD).
The student is initialized from the SFT checkpoint, while a frozen server-side model using the FLUX.2 VAE serves as the teacher.
The teacher's latent space is compatible with that of DreamLite2's autoencoder, enabling direct velocity supervision despite differences in their backbone architectures.
Following DanceOPD~\cite{zhou2026danceopd}, the student starts from Gaussian noise and performs a rollout conditioned on $c$ without tracking gradients, yielding the query state $z_k$ at timestep $t_k$. Here, $k \in \{0,\ldots,19\}$ indexes the student's 20 denoising steps.
The student is optimized using the velocity-matching objective:
{
\setlength{\abovedisplayskip}{4pt}
\setlength{\belowdisplayskip}{4pt}
\setlength{\abovedisplayshortskip}{0pt}
\setlength{\belowdisplayshortskip}{4pt}
\begin{equation}
    \mathcal{L}_{\mathrm{OPD}}
    =
    \mathbb{E}_{c,k,z_k}
    \left[
        \left\|
            v_{\theta}(z_k,t_k,c)
            -
            \operatorname{sg}\!\left[v_T(z_k,t_k,c)\right]
        \right\|_2^2
    \right],
    \label{eq:t2i_expert_opd}
\end{equation}
}%
where $v_{\theta}$ and $v_T$ denote the student and teacher velocity predictions for the same query, respectively, and $\operatorname{sg}$ denotes stop-gradient.
During generation-expert refinement, query indices are sampled uniformly from $\{10,\ldots,14\}$. We analyze this choice in Sec.~\ref{OPD_Abalation}.

To improve detail fidelity, we additionally apply VGG perceptual and style supervision to the decoded clean-image predictions~\cite{Johnson2016Perceptual}.
Let $\hat{x}_\theta$ and $\hat{x}_T$ denote the clean image predictions of student and teacher models, respectively, obtained from the same query state and condition. 
The VGG objective is defined as:
\begin{equation}
\begin{aligned}
\mathcal{L}_{\mathrm{VGG}}
={}&
\mathbb{E}_{c,k,x}\Big[
\alpha_{\mathrm{feat}}
\left\|\Phi(\hat{x}_\theta)-\Phi(\hat{x}_T)\right\|_1
+
\alpha_{\mathrm{style}}
\sum_{\ell\in\mathcal{S}}
\left\|G_\ell(\hat{x}_\theta)-G_\ell(\hat{x}_T)\right\|_1
\Big],
\end{aligned}
\label{eq:training_vgg}
\end{equation}
where $\Phi$ denotes frozen VGG network and $G_\ell$ is the normalized Gram matrix at style layer $\ell\in\mathcal{S}$.
All $L_1$ terms use element-wise averaging.
This objective is applied only at query indices $k\in\{10,\ldots,14\}$.
%

%
To leverage teacher guidance to improve structural coherence, aesthetics, and text--image alignment while preserving the student's generative priors, we also supplement OPD with the flow-matching loss $\mathcal{L}_{\mathrm{FM}}$ (Eq.~\eqref{eq:fm_loss}) to anchor teacher-guided refinement to the original training distribution.

The overall distillation objective for the Generation Expert is a weighted sum of these three losses:
\begin{equation}
\begin{aligned}
\mathcal{L}_{\mathrm{T2I\text{-}OPD}}
={}&
\lambda_{\mathrm{OPD}}\mathcal{L}_{\mathrm{OPD}}
+
\lambda_{\mathrm{FM}}\mathcal{L}_{\mathrm{FM}} +
\lambda_{\mathrm{VGG}}\mathcal{L}_{\mathrm{VGG}},
\end{aligned}
\label{eq:training_distillation_objective}
\end{equation}
with target weights
$\lambda_{\mathrm{OPD}}=\lambda_{\mathrm{FM}}=1$ and $\lambda_{\mathrm{VGG}}=0.02$. Our experiments show that, despite the heterogeneous teacher and student architectures, this distillation effectively transfers generation capabilities to DreamLite2, improving text--image alignment, aesthetics, and portrait fidelity.

\noindent\textbf{Editing Expert Optimization.}
In parallel with generation expert distillation, we optimize an editing expert from the same SFT checkpoint through Reward Feedback Learning (ReFL)~\cite{xu2023imagereward}, following DreamLite~\cite{feng2026dreamlite}.
Specifically, we employ a frozen EditReward model~\cite{wu2026editreward} to provide reward supervision for editing quality and instruction adherence.
Given an editing condition $c$ comprising the instruction and reference images, a clean latent prediction at a sampled denoising timestep is decoded into $\hat{x}$ and scored by EditReward to obtain a scalar reward $r(c,\hat{x})$.
Gradients are propagated through the frozen reward model and the differentiable prediction and decoding path to update the editing expert.
ReLU-truncated reward objective is adopted:
{
\begin{equation}
    \mathcal{L}_{\mathrm{edit\text{-}RL}}
    =
    \mathbb{E}_{c,x}
    \left[
        -\max\left(0,r(c,\hat{x})-b\right)
    \right],
    \label{eq:editing_expert_rl}
\end{equation}
}%
where $b=2.5$ is the reward threshold introduced to ensure training stability and mitigate reward hacking.
Compared with OPD from the server-side teacher, our experiments show that reward-based optimization achieves better editing instruction adherence.
The optimized expert is frozen and used as the editing teacher for subsequent multi-teacher OPD.

\subsubsection{Multi-Teacher On-Policy Distillation}
\label{sec:multi_teacher_opd}

We finally consolidate the complementary capabilities of the frozen generation and editing experts into a unified student through task-routed OPD.
For each task $a\in\{\mathrm{T2I},\mathrm{Edit}\}$, the corresponding expert $T_a$ provides supervision, with the editing expert covering both single- and multi-image editing.
We train the unified student using the same weighted objective as in Eq.~\eqref{eq:training_distillation_objective}. 
For the $\mathcal{L}_{\mathrm{OPD}}$ term, we sample the query index $k$ uniformly from $\{0,\ldots,19\}$, covering the full 20-step student schedule.
At the corresponding state on the student's own trajectory, we match the student's classifier-free-guided velocity prediction to that of the task-specific expert.
This task-dependent routing transfers both experts' capabilities, while retaining a unified model for inference.

\subsection{Few-Step On-Device Inference}
\label{sec:method_inference}

Reducing the sampling step is essential for mobile deployment.
To reduce latency while maintaining quality, we adopt a two-stage distillation strategy: on-policy step distillation first compresses the 20-step model into a 4-step student, followed by DMD2 refinement to improve the quality.

\begin{figure*}[t]
    \centering
    \includegraphics[width=\textwidth]{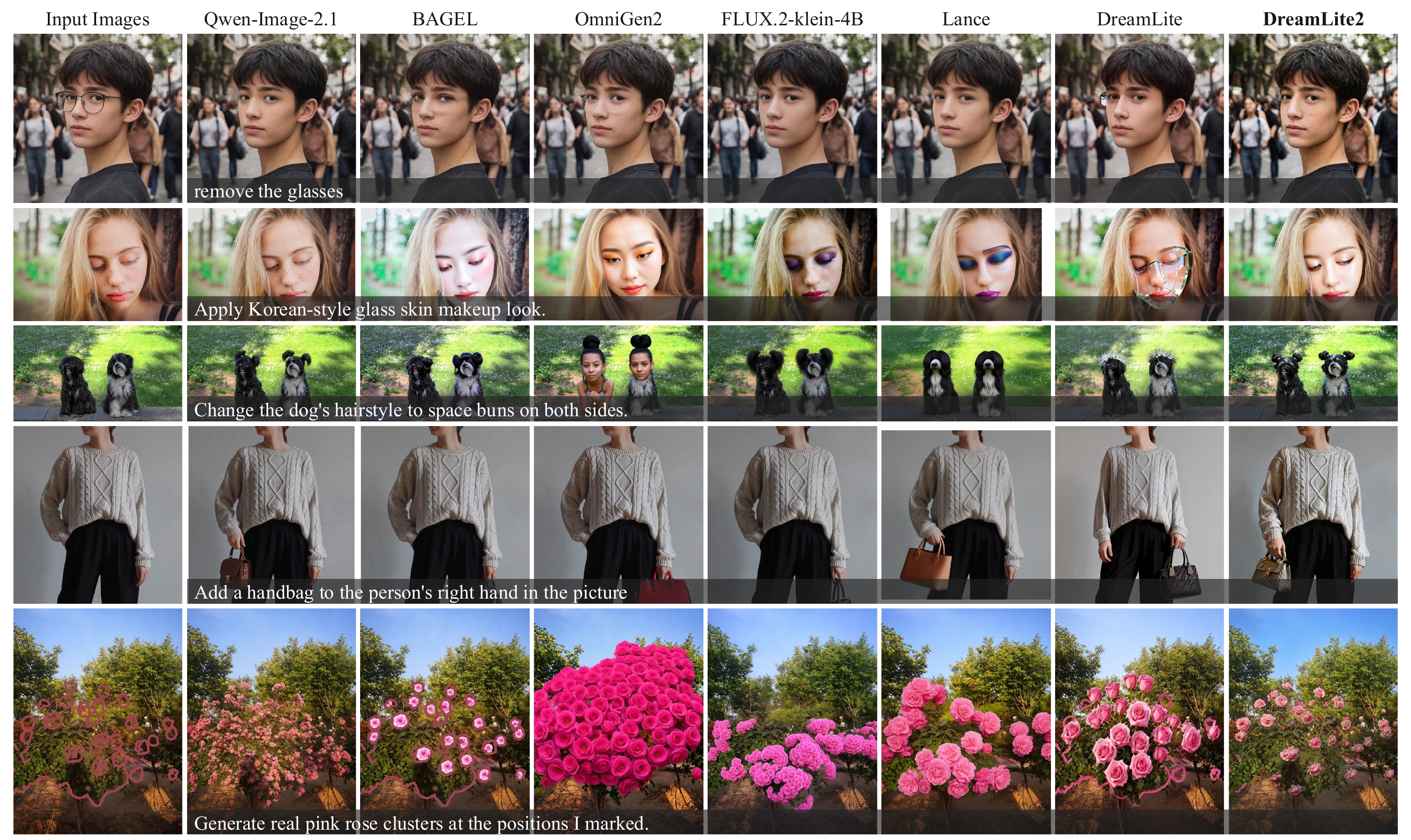}
    \caption{Qualitative comparison of single-image editing results. DreamLite2 also supports scribble-guided interactive editing. Editing instructions are shown below the images.}
    \label{fig:edit}
\end{figure*}

\begin{figure*}[t]
    \centering
    \includegraphics[width=\textwidth]{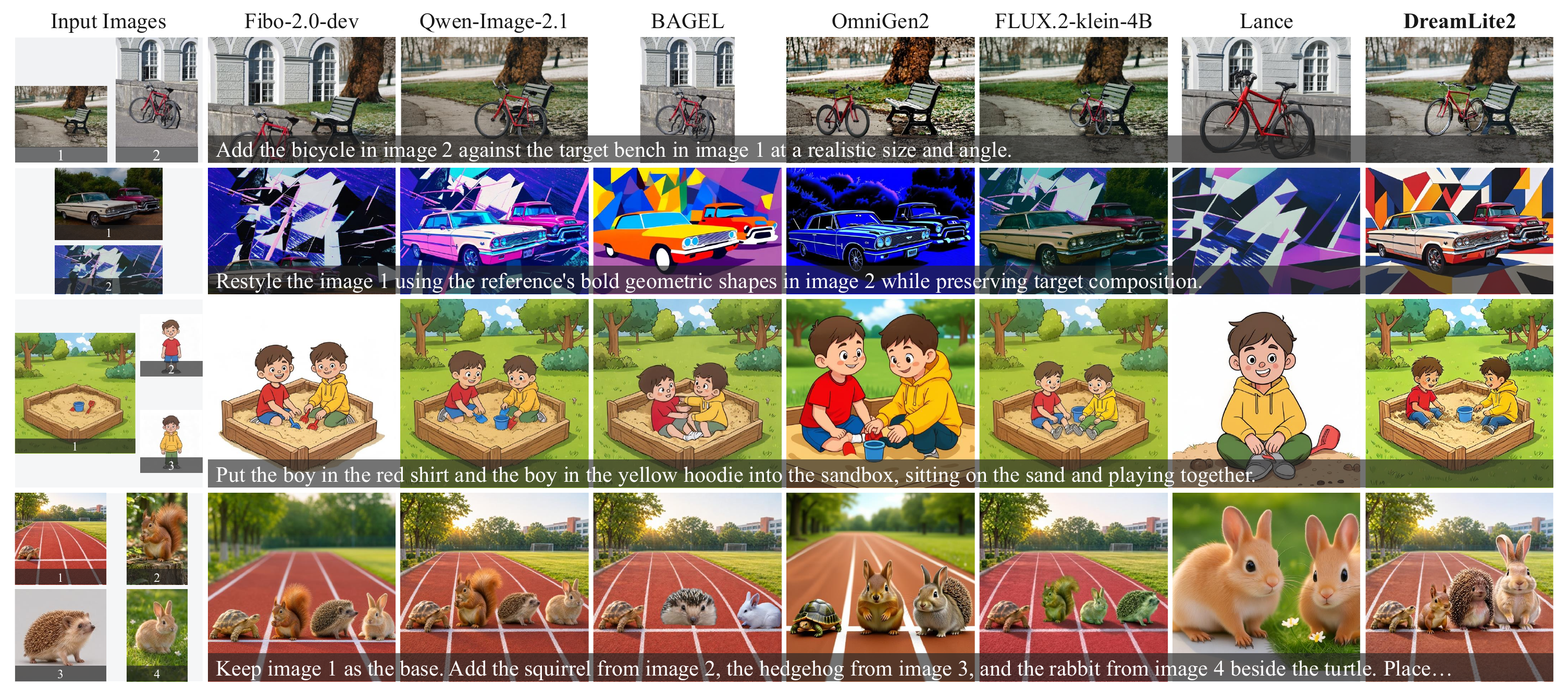}
    \caption{Qualitative comparison of multi-image editing results. DreamLite2 accepts up to four reference images as input. Editing instructions are shown below the images.}
    \label{fig:multi_edit}
\end{figure*}

\subsubsection{On-Policy Step Distillation}
\label{sec:step_distillation}

We first use the frozen unified 20-step model as a teacher and train a 4-step student through on-policy step distillation.
During training, the student rolls out along the 4-step schedule without gradient tracking.
At a sampled coarse timestep {$t_k$}, the teacher starts from the student-generated state {\small$z_{t_k}^{S}$} and performs five fine-grained updates to reach the next coarse timestep {$t_{k+1}$}, producing the endpoint {\small$z_{t_{k+1}}^{T}$}.
The student is trained to approximate this multi-step transition:
{
\setlength{\abovedisplayskip}{4pt}
\setlength{\belowdisplayskip}{4pt}
\setlength{\abovedisplayshortskip}{0pt}
\setlength{\belowdisplayshortskip}{4pt}
\begin{equation}
    \mathcal{L}_{\mathrm{step}}
    =
    \mathbb{E}_{c,k,z_{t_k}^{S}}
    \left[
        \left\|
            v_\theta(z_{t_k}^{S},t_k,c)
            -
            \operatorname{sg}
            \left[
                \frac{
                    z_{t_{k+1}}^{T}-z_{t_k}^{S}
                }{
                    t_{k+1}-t_k
                }
            \right]
        \right\|_2^2
    \right],
    \label{eq:on_policy_step_distillation}
\end{equation}
}%
where $c$ denotes the generation or editing condition and
$\operatorname{sg}$ denotes stop-gradient.
By supervising states encountered along the student's own trajectories, this stage provides an effective initialization for 4-step generation and editing.

\subsubsection{Distribution Matching Distillation}
\label{sec:distribution_matching_refinement}

Although on-policy step distillation provides a stable 4-step model, the outputs can still exhibit structural inconsistencies and loss of fine-grained detail.
We therefore use DMD2~\cite{yin2024improved} to refine the 4-step student through distribution-level optimization.
We initialize the DMD2 student with the weights of the distilled 4-step model.
DMD2 refines the student's output distribution using the difference between teacher and student score estimates.
The teacher score is provided by the frozen unified model, while the student score is estimated by an online fake-score model trained on student-generated samples.
The total training objective is:
{
\begin{equation}
    \mathcal{L}_{\mathrm{distill}}
    =
    \mathcal{L}_{\mathrm{DMD}}
    +
    \lambda_{\mathrm{adv}}\mathcal{L}_{\mathrm{adv}},
    \label{eq:distribution_matching_refinement}
\end{equation}
}%
where {$\mathcal{L}_{\mathrm{DMD}}$} denotes the distribution matching objective,
{$\mathcal{L}_{\mathrm{adv}}$} denotes the adversarial loss, and
{$\lambda_{\mathrm{adv}}$} is a weight hyper-parameter.
Further analysis in Sec.~\ref{sec:distillation} shows that our two-stage strategy better preserves editing capabilities than  applying DMD2 directly and achieves better structural coherence and detail than on-policy step distillation alone.

\subsubsection{Deployment configuration}
\label{sec:method_deploy}
We use the mixed-precision inference to reduce model storage and memory usage while retaining higher precision for numerically sensitive operations.
On iOS, the DiT weights are stored in FP16, while the linear-attention core (\ie, feature mapping, RoPE and matrix multiplications) and normalization statistics are computed in FP32.
For the text encoder, we apply 4-bit affine quantization with a group size of 64 to the token embedding and MLP projection weights, while retaining all attention projection weights in FP16.
The main activation path uses FP16, with FP32 computation for the GatedDeltaNet recurrent state and accumulation, RMSNorm reductions, and output gating.
The final conditioning features are cast to FP32 before being passed to the DiT.
The TAEF2 encoder and decoder use FP16 weights and internal computation, including GroupNorm statistics, with FP32 tensors at their external interfaces.
On Android, the DiT is exported as an FP16 graph with numerical stabilization for linear attention and RMS normalization.
To limit intermediate magnitudes, we rescale RMS normalization inputs before squaring and key/value tensors before linear-attention matrix products, with compensating factors that preserve the original expressions in exact arithmetic.
The image autoencoder uses FP16 weights alongside a 4-bit quantized text encoder.

%% file: sec/5_exp.tex
\section{Experiments}
\subsection{Implementation Details}

\subsubsection{Evaluation Benchmarks}
We evaluate DreamLite2 on eight benchmarks covering image
generation and editing.
We evaluate text-to-image generation on GenEval~\cite{ghosh2023geneval}, GenEval2~\cite{kamath2025geneval}, DPG-Bench~\cite{hu2024ella}, and Qwen-Image-Bench~\cite{li2026qwen}.
These benchmarks provide a comprehensive measurement of the model’s ability to generate high-quality and semantically consistent images from text prompts.
For image editing, we use ImgEdit-Bench~\cite{ye2026imgedit},
GEdit-Bench~\cite{liu2025step1x-edit}, and REDEdit-Bench~\cite{team2026firered}
to assess instruction adherence, perceptual quality,
and preservation of content unrelated to the requested edits.
To better align our DreamLite2 with real-world mobile requirements, we also introduce a benchmark MoI-Bench~\cite{feng2026moi} and evaluate our model on it, which covers image generation and single- and multi-image editing.

\begin{table*}[t]
    \centering
    \caption{
    Quantitative comparison of image generation and editing models across eight benchmarks. \textbf{Bold} and \underline{underlined} values indicate the best and second-best scores, respectively, among models with fewer than 1B parameters. Dashes indicate unsupported editing tasks. $\dagger$, $\ddagger$, and \S{} denote generation resolutions of $512\,\mathrm{px}$, $2048\,\mathrm{px}$, and $768\,\mathrm{px}$, respectively.
    With a 0.39B-parameter denoising backbone, DreamLite2 achieves competitive performance relative to larger server-side models. 
    The ``-mobile'' label denotes its four-step variant.
    Looped-DiT achieves better generation performance through its looping mechanism, but incurs higher latency.}
    \label{tab:benchmark_comparison}

    \small
    \setlength{\tabcolsep}{5pt}

    \begin{adjustbox}{max width=0.99\textwidth}
    \begin{tabular}{l|c|cccccccc}
    \toprule
    \multirow{2}{*}{\textbf{Model}}
    & \multirow{2}{*}{\textbf{Param.}}
    & \multicolumn{4}{c}{\textbf{Generation Benchmarks}}
    & \multicolumn{4}{c}{\textbf{Editing Benchmarks}} \\
    \cmidrule(lr){3-6}
    \cmidrule(lr){7-10}
    & &
    \textbf{GenEval}$\uparrow$
    & \textbf{GenEval2}$\uparrow$
    & \textbf{DPG}$\uparrow$
    & \textbf{Qwen}$\uparrow$
    & \textbf{ImgEdit}$\uparrow$
    & \textbf{GEdit}$\uparrow$
    & \textbf{RedBench}$\uparrow$
    & \textbf{MoI}$\uparrow$ \\
    \midrule

    FLUX.2-klein-9B~\cite{bfl2026flux2kleinbase9b}
    & 9B & 0.82 & 76.4 & 85.6 & 49.8 & 4.23 & 7.71 & 3.75 & 0.81 \\
    Fibo-2.0-dev~\cite{gutflaish2025generating}
    & 8B & 0.82 & 72.8 & 87.7 & 49.9 & 4.16 & 7.60 & 3.91 & 0.84 \\
    Qwen-Image-2.1$^{\ddagger}$~\cite{qwen2026qwenimage21}
    & 7B & 0.52 & 61.1 & 84.4 & 54.6 & 4.47 & 7.92 & 4.12 & 0.86 \\
    BAGEL~\cite{deng2025emerging}
    & 7B & 0.82 & 70.2 & 85.1 & 41.6 & 3.42 & 7.20 & 3.09 & 0.60 \\
    LongCat-Image~\cite{team2025longcat}
    & 6B & 0.87 & 77.9 & 86.8 & 48.1 & 4.49 & 7.55 & 3.91 & 0.67 \\
    Z-Image~\cite{cai2025z}
    & 6B & 0.84 & 80.7 & 86.8 & 48.4 & - & - & - & 0.12 \\
    FLUX.3-Klein~\cite{bfl2026flux3image}
    & 6B & 0.78 & 77.2 & 85.8 & 53.1 & 3.98 & 6.95 & 3.77 & 0.81 \\
    OmniGen2~\cite{wu2025omnigen2}
    & 4B & 0.80 & 68.1 & 83.6 & 41.1 & 3.44 & 6.79 & 2.61 & 0.54 \\
    Mage-Flow~\cite{zhang2026mageflow}
    & 4B & 0.89 & 77.2 & 85.1 & 47.6 & 4.33 & 6.98 & 3.62 & 0.12 \\
    FLUX.2-klein-4B~\cite{bfl2026flux2kleinbase4b}
    & 4B & 0.77 & 67.1 & 82.8 & 47.0 & 4.01 & 7.14 & 3.40 & 0.74 \\
    Lance\textsuperscript{\S}~\cite{fu2026lance}
    & 3B & 0.90 & 75.6 & 84.7 & 42.8 & 4.45 & 7.30 & 2.85 & 0.60 \\

    \midrule

    InternVL-U~\cite{tian2026internvl}
    & 1.7B & 0.85 & 73.0 & 85.2 & 40.7 & 3.94 & 6.88 & 1.45 & 0.39 \\
    SANA-1.6B~\cite{xie2025sana}
    & 1.6B & 0.67 & 58.8 & 84.8 & 41.8 & - & - & - & 0.10 \\
    Hunyuan-DiT~\cite{li2024hunyuandit}
    & 1.5B & 0.63 & 49.6 & 78.9 & 39.0 & - & - & - & 0.10 \\
    MEISSONIC~\cite{bai2024meissonic}
    & 1B & 0.54 & 41.6 & 69.8 & 30.1 & - & - & - & 0.08 \\

    \midrule

    SANA-0.6B~\cite{xie2025sana}
    & 0.6B & 0.64 & 61.3 & 83.6 & 38.6 & - & - & - & 0.10 \\
    SANA-Sprint~\cite{chen2025sana}
    & 0.6B & 0.76 & 61.1 & 81.4 & 40.7 & - & - & - & 0.10 \\
    Nitro-E-GRPO~\cite{shen2025mmdit}
    & 0.3B & 0.70 & 57.3 & 80.0 & 35.1 & - & - & - & 0.09 \\
    Mobile-O$^{\dagger}$~\cite{shaker2026mobile}
    & 0.5B & 0.74 & 60.2 & 74.3 & 33.8 & 2.34 & 2.49 & 1.30 & 0.13 \\
    Looped-DiT-B32$^{\dagger}$~\cite{chng2026looped}
    & 0.26B & \underline{0.85} & \underline{75.4}
    & 85.2 & 37.5 & - & - & - & 0.10 \\
    Looped-DiT-B16$^{\dagger}$~\cite{chng2026looped}
    & 0.26B & \textbf{0.87} & \textbf{79.0}
    & \textbf{86.7} & 43.7 & - & - & - & 0.11 \\
    DreamLite~\cite{feng2026dreamlite}
    & 0.39B & 0.72 & 66.1 & 85.8 & 40.4
    & \textbf{4.11} & 6.88 & 3.0 & 0.52 \\
    DreamLite-mobile~\cite{feng2026dreamlite}
    & 0.39B & 0.70 & 66.0 & 84.7 & 41.3
    & 3.76 & 6.66 & 2.44 & 0.51 \\

    \midrule

    DreamLite2
    & 0.39B & 0.75 & 66.3 & 85.1
    & \textbf{46.0} & \underline{4.05}
    & \textbf{7.40} & \textbf{3.29} & \textbf{0.72} \\
    DreamLite2-mobile
    & 0.39B & 0.72 & 65.8 & \underline{86.4}
    & \underline{44.4} & 3.83 & \underline{7.26}
    & \underline{3.21} & \underline{0.70} \\

    \bottomrule
    \end{tabular}
    \end{adjustbox}
\end{table*}

\subsubsection{Baselines}
We compare DreamLite2 with three categories of baselines:
\textit{Server-side Generative Models} ($\geq 2$B),
\textit{Lightweight Generative Models} ($< 2$B), and
\textit{On-device Generative Models} ($< 1$B).
For a fair comparison, we evaluate Fibo-2.0-dev~\cite{gutflaish2025generating} and FLUX.3-Klein~\cite{bfl2026flux3image} using the original benchmark prompts without model-specific prompt engineering.
For Mage-Flow~\cite{zhang2026mageflow} and LongCat-Image~\cite{team2025longcat}, we evaluate their separate generation and editing models.
All models use their default inference settings and output resolutions.
Qwen-Image-2.1~\cite{qwen2026qwenimage21} and Lance~\cite{fu2026lance} generate images at \(2048_{\mathrm{px}}\) and \(768_{\mathrm{px}}\), respectively, while Mobile-O~\cite{shaker2026mobile} and Looped-DiT~\cite{chng2026looped} generate at \(512_{\mathrm{px}}\). All other models generate at \(1024_{\mathrm{px}}\).

\subsection{Performance Comparison and Analysis}
\subsubsection{Quantitative Results}
Table~\ref{tab:benchmark_comparison} compares DreamLite2 with baseline methods across eight benchmarks, where the ``-mobile'' suffix denotes few-step variants.
With only a 0.39B-parameter denoising backbone, DreamLite2 achieves competitive performance relative to larger server-side models across generation and editing tasks.
For text-to-image generation, Looped-DiT~\cite{chng2026looped} achieves the highest scores among on-device models, but at substantially higher inference cost.
In our measurements, its default \(512_{\mathrm{px}}\) generation incurs approximately $9\times$ the latency of DreamLite2's \(1024_{\mathrm{px}}\) generation, highlighting DreamLite2's favorable quality-latency trade-off.
For image editing, DreamLite2 achieves results comparable to BAGEL~\cite{deng2025emerging} and OmniGen2~\cite{wu2025omnigen2} on both GEdit-Bench and REDEdit-Bench.
MoI-Bench further evaluates output quality together with task coverage.
DreamLite2 achieves a higher overall score on this benchmark, demonstrating its ability to combine broad task support with strong output quality.

\subsubsection{Qualitative Results}
Figures~\ref{fig:t2i}, \ref{fig:edit}, and~\ref{fig:multi_edit} present qualitative comparisons for text-to-image generation, single-image editing, and multi-image editing, respectively.
DreamLite2 exhibits high visual fidelity and strong instruction adherence, rendering finer facial details.
Compared with Mobile-O, SANA, and DreamLite, it produces more photorealistic portraits with more coherent facial structure.
With a denoising backbone of only 0.39B parameters, DreamLite2 achieves competitive performance against larger server-side models across image generation and editing tasks.
For single-image editing, DreamLite2 produces more convincing results when adding objects, modifying attributes, and applying makeup. It also supports user-drawn annotations to guide edits, enabling spatial control beyond textual instructions.
As shown in Figure~\ref{fig:multi_edit}, DreamLite2 supports editing with up to four input images, faithfully reproducing the reference style and naturally integrating objects from the reference images into the target scene.



\subsection{Ablation Study}
\subsubsection{Model Architecture}
\begin{figure}[t]
    \centering
    \begin{subfigure}[t]{0.49\columnwidth}
        \centering
        \includegraphics[width=\linewidth]{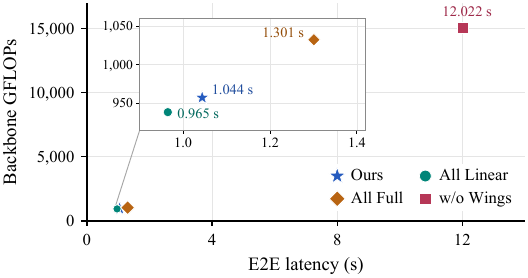}
        \caption{Text-to-image generation.}
        \label{fig:architecture_ablation_T2I}
    \end{subfigure}
    \hfill
    \begin{subfigure}[t]{0.49\columnwidth}
        \centering
        \includegraphics[width=\linewidth]{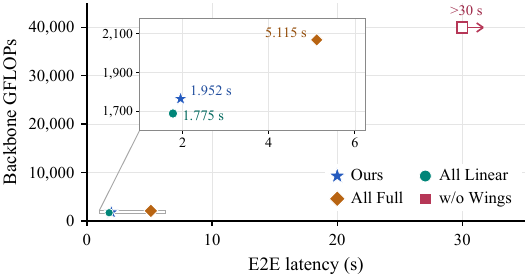}
        \caption{Single-image editing.}
        \label{fig:architecture_ablation}
    \end{subfigure}
    \caption{Ablation comparison of architectural variants on (a) text-to-image generation and (b) single-image editing.}
    \label{fig:architecture_vae_ablation}
\end{figure}

To select a suitable architecture for on-device generation, we compare four variants: (i) \emph{All Full}, with full attention in all 20 blocks; (ii) \emph{All Linear}, with linear attention in all 20 blocks; (iii) \emph{Ours}, with a $2$ Full--$16$ Linear--$2$ Full attention layout; and (iv) \emph{w/o Wing}, which retains our attention layout but removes the downsampling and upsampling wings.
Figures~\ref{fig:architecture_ablation_T2I} and~\ref{fig:architecture_ablation} compare end-to-end inference latency across architectural variants for text-to-image generation and single-image editing, respectively.
For text-to-image generation, \emph{All Full} incurs only a modest latency overhead relative to the hybrid configuration, while the variant without convolutional wings exhibits the highest latency.
In single-image editing, the additional source-image tokens lengthen the input sequence, increasing the cost of full attention and making the latency overhead of \emph{All Full} more pronounced.
We therefore select the hybrid configuration with convolutional wings for its favorable trade-off between generation quality and inference latency.

\subsubsection{Comparison of Image Autoencoders}
\label{sec:vae}

\begin{figure}[t]
    \centering
    \begin{subfigure}[t]{0.375\linewidth}
        \vspace{0pt}
        \centering
        \includegraphics[width=\linewidth]{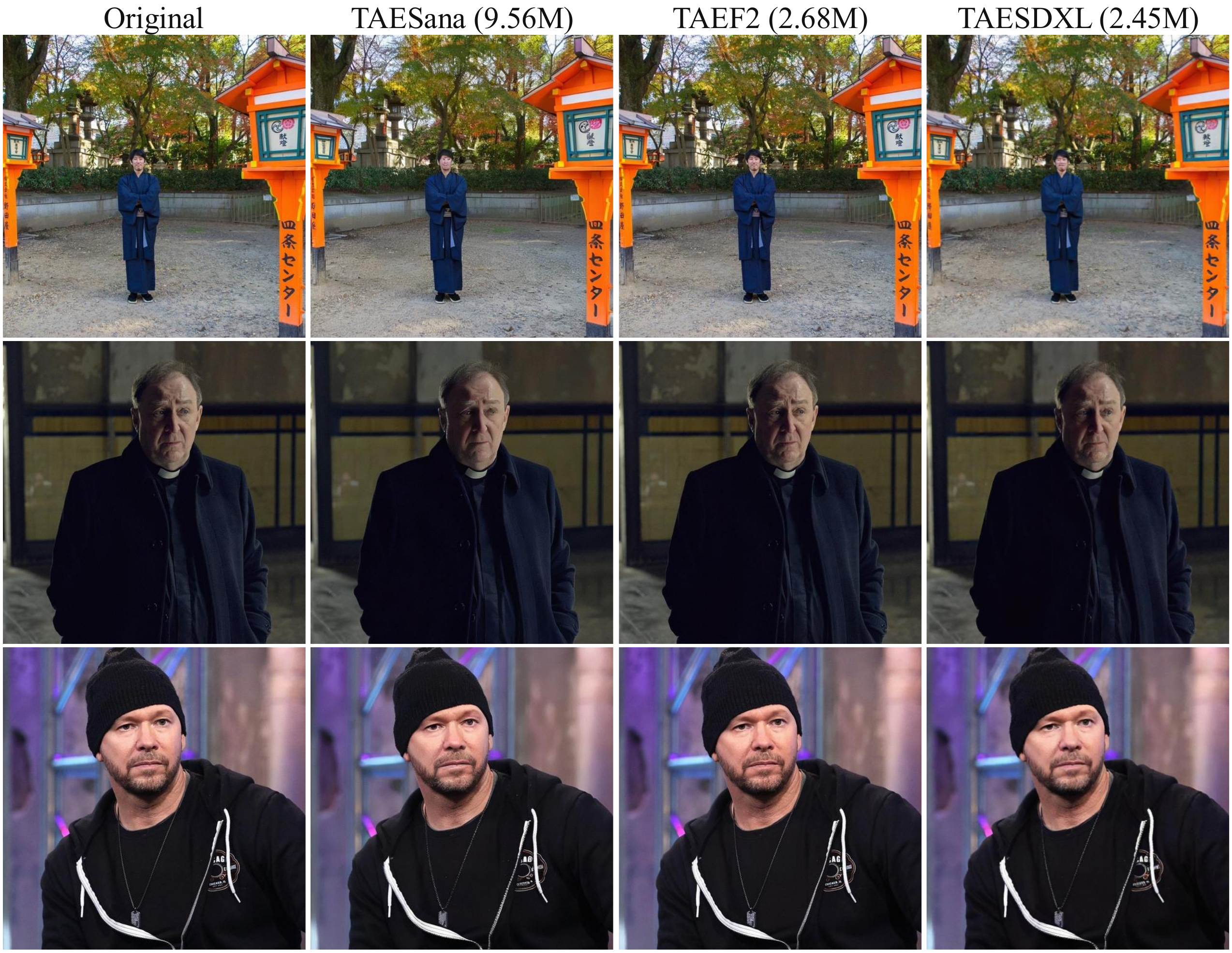}
        \captionsetup{skip=3pt}
        \caption{Face reconstruction across VAEs.}
        \label{fig:vae_ablation}
    \end{subfigure}\hfill
    \begin{subfigure}[t]{0.605\linewidth}
        \vspace{0pt}
        \centering
        \includegraphics[width=\linewidth]{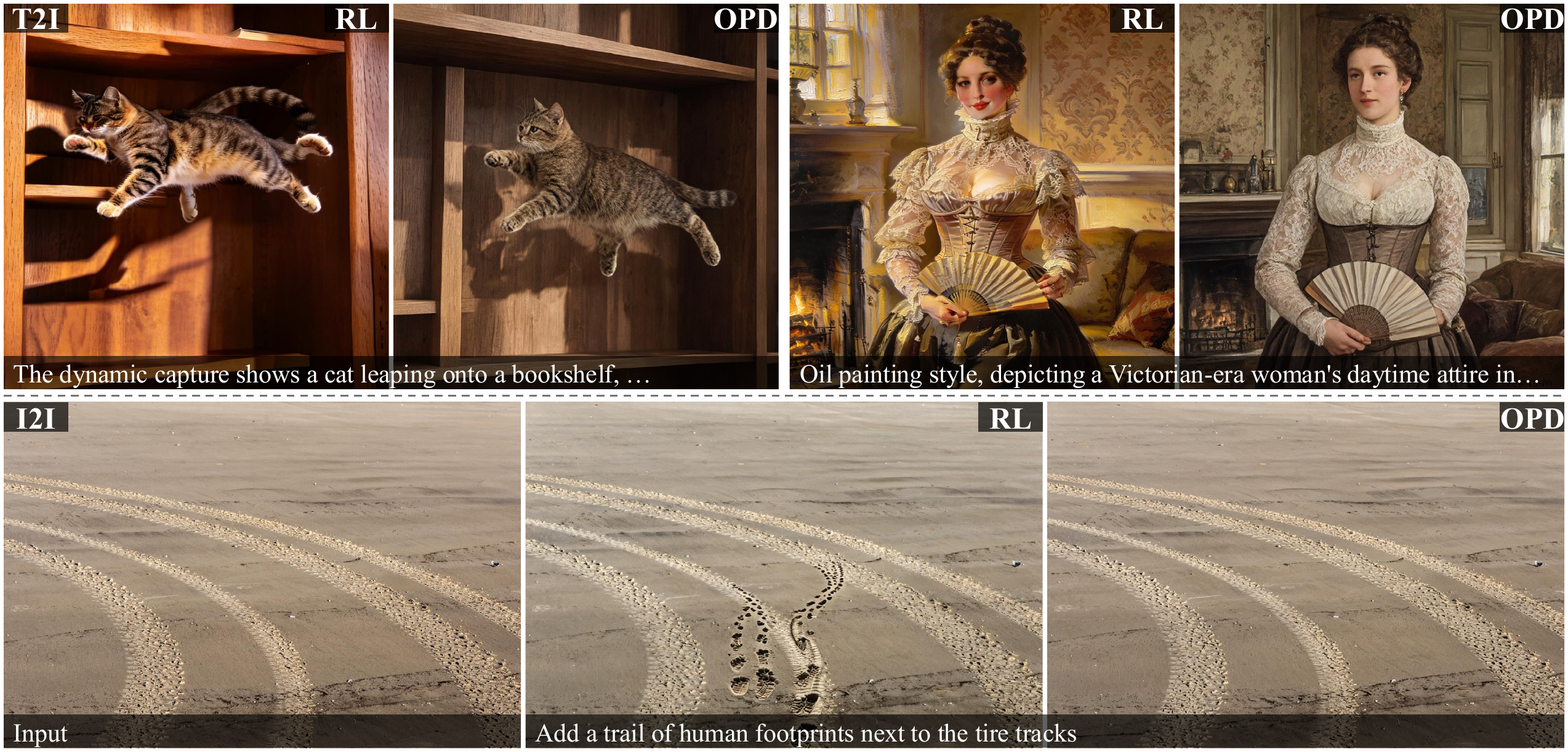}
        \captionsetup{skip=3pt}
        \caption{RL- and OPD-trained experts.}
        \label{fig:rl-opd}
    \end{subfigure}

    \caption{\textbf{Qualitative comparison of image autoencoders and
    post-training strategies.}
    (a) Face reconstruction with different image autoencoders.
    (b) Outputs of RL- and OPD-trained experts on text-to-image
    generation (top row) and single-image editing (bottom row).}
    \label{fig:post_training_ablation}
\end{figure}

\begin{table*}[t]
    \centering
    \caption{Reconstruction quality and efficiency of compact image
    autoencoders. Bold indicates the best reconstruction score per metric.}
    \label{tab:vae_comparison}
    \small
    \setlength{\tabcolsep}{2pt}
    \begin{tabular*}{\textwidth}{
        @{\extracolsep{\fill}}*{7}{c}@{\hspace{10pt}}*{3}{c}@{}
    }
        \toprule
        \multirow{2}{*}{\textbf{VAE}}
        & \multirow{2}{*}{\textbf{Latent}} 
        & \multirow{2}{*}{\textbf{Param.}} 
        & \multicolumn{4}{c}{\textbf{Reconstruction quality}}
        & \multicolumn{3}{c}{\textbf{Reconstruction latency}} \\
        \cmidrule(lr){4-7}\cmidrule(lr){8-10}
        & & 
        & \textbf{rFID} $\downarrow$
        & \textbf{LPIPS} $\downarrow$
        & \textbf{PSNR} $\uparrow$
        & \textbf{SSIM} $\uparrow$
        & \textbf{Encoder} (ms) $\downarrow$
        & \textbf{Decoder} (ms) $\downarrow$
        & \textbf{Total} (ms) $\downarrow$ \\
        \midrule
        TAESana & f32c32 & 9.56M
        & 0.503 & 0.139 & 26.243 & 0.777
        & 2.24 & 11.42 & 13.00 \\
        TAEF2 & f8c32 & 2.68M
        & \textbf{0.085} & \textbf{0.038}
        & \textbf{34.956} & \textbf{0.962}
        & 12.48 & 13.02 & 25.46 \\
        TAESDXL & f8c4 & 2.45M
        & 0.412 & 0.128 & 28.706 & 0.857
        & 9.87 & 10.58 & 20.42 \\
        \bottomrule
    \end{tabular*}
\end{table*}

We compare three compact image autoencoders (TAESDXL~\cite{madebyollin2023taesdxl}, TAEF2~\cite{bohan2026taef2}, and TAESana~\cite{madebyollin2025taesana}), each with fewer than 10 million parameters. All models are evaluated on the same device in FP16 at an input resolution of $1024 \times 1024$.
We assess reconstruction quality using four complementary metrics. Reconstruction Fr\'echet Inception Distance (rFID) measures the distributional discrepancy between original and reconstructed image sets by comparing Gaussian approximations of their Inception feature distributions. Learned Perceptual Image Patch Similarity (LPIPS) measures the perceptual distance between each original image and its reconstruction. Peak signal-to-noise ratio (PSNR) quantifies pixel-level fidelity based on mean squared error, while the Structural Similarity Index (SSIM) assesses similarity in luminance, contrast, and local structure. Lower rFID and LPIPS values and higher PSNR and SSIM values indicate better reconstruction quality.

We evaluate each autoencoder by reconstructing reference images from ImgEdit-Bench~\cite{ye2026imgedit}.
Table~\ref{tab:vae_comparison} reports these metrics alongside encoding, decoding, and total reconstruction latency.
Distilled from the FLUX.2 VAE~\cite{flux2025}, TAEF2 achieves comparable reconstruction quality with only 2.68M parameters. As shown in Figure~\ref{fig:vae_ablation}, TAEF2 faithfully preserves facial
structure and fine details when reconstructing small faces. TAESana
introduces severe facial distortions, and TAESDXL produces noticeably
blurred facial features. Since faithful reconstruction of small faces
is important for preserving facial appearance during image editing,
we adopt TAEF2 as our image autoencoder.

\subsubsection{VGG and Flow Matching Losses in OPD}
\label{OPD_loss}

\begin{figure}[t]
    \centering
    \begin{subfigure}[t]{0.5057\linewidth}
        \centering
        \vspace{0pt}%
        \includegraphics[width=\linewidth]{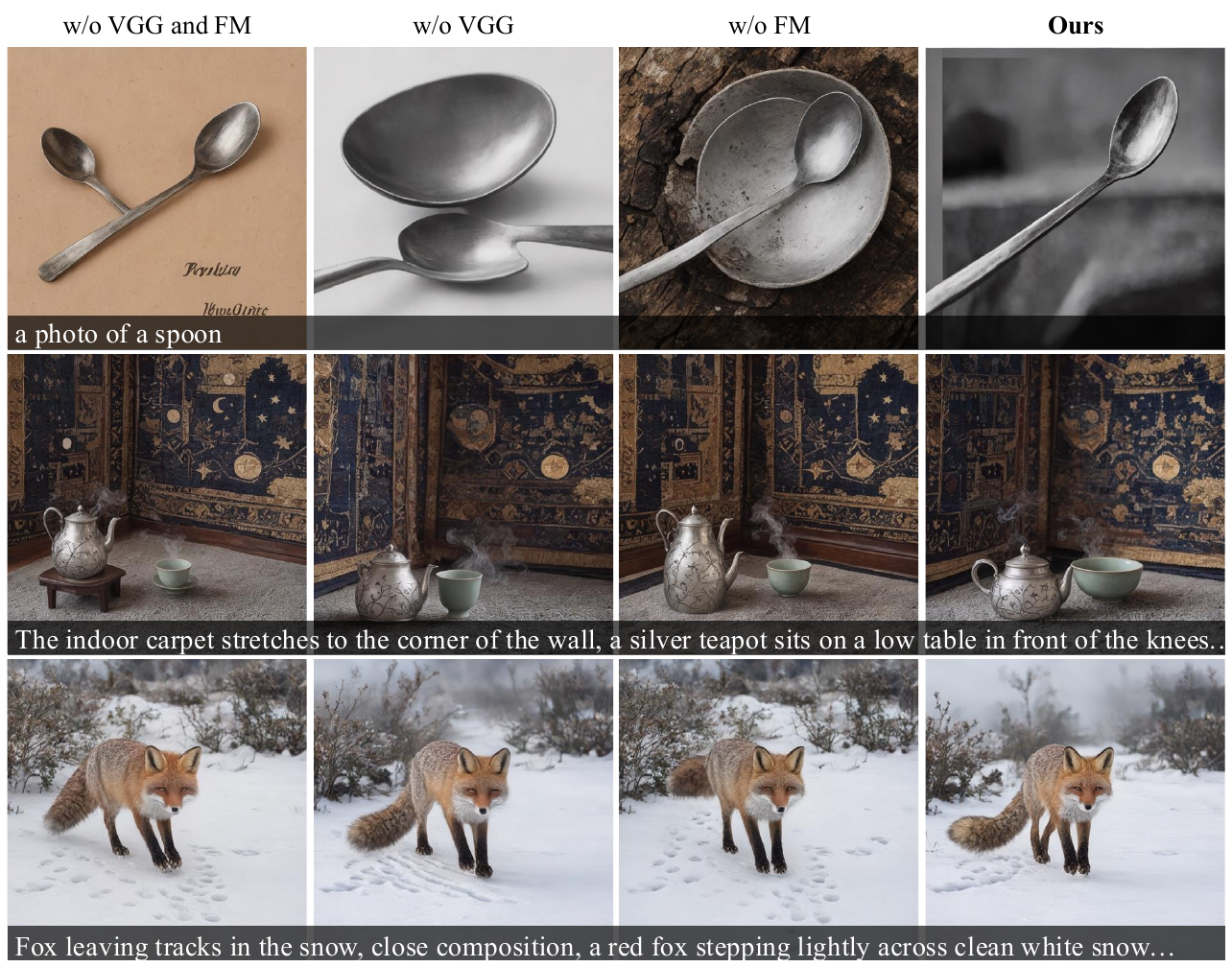}
        \captionsetup{skip=3pt}
        \caption{Loss configurations.}
        \label{fig:opd_loss_ablation}
    \end{subfigure}\hfill%
    \begin{subfigure}[t]{0.4743\linewidth}
        \centering
        \vspace{0pt}%
        \includegraphics[width=\linewidth]{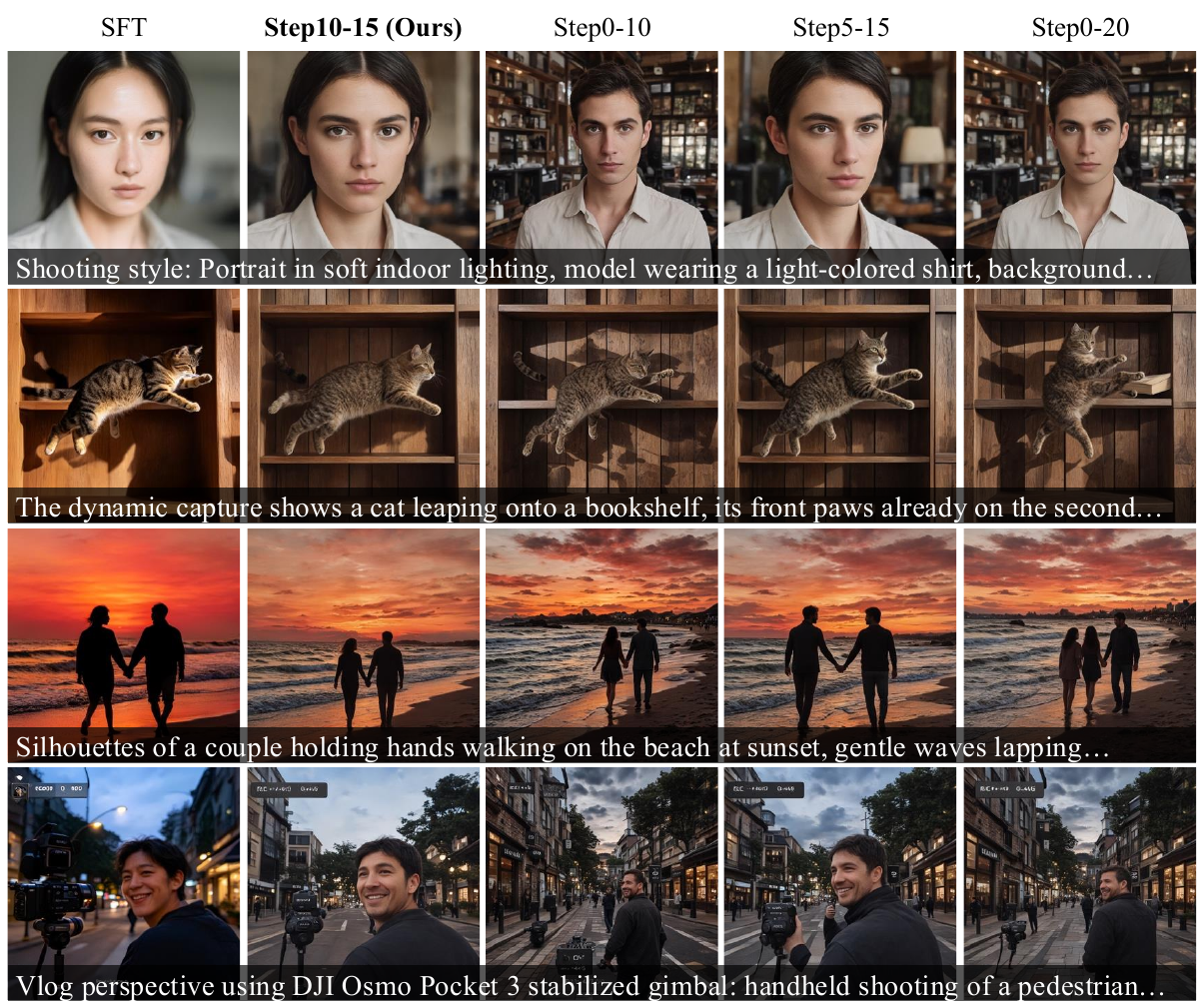}
        \captionsetup{skip=3pt}
        \caption{Query-step ranges.}
        \label{fig:opd_query_ablation}
    \end{subfigure}

    \caption{\textbf{Qualitative ablation of OPD for the Generation Expert.}
    We compare images generated after varying (a) the loss configuration and
    (b) the range of denoising steps at which the teacher is queried. All query-step ranges exclude the upper endpoint.}
    \label{fig:opd_generation_ablation}
\end{figure}

To assess how the loss terms affect the generation expert's text-to-image performance, we evaluate the OPD loss alone and in combination with the VGG loss, the flow matching (FM) loss, or both.
We train each of the four variants for $8$K iterations with all other training settings fixed.
Table~\ref{tab:opd_loss_ablation} reports the Qwen-Image-Bench results, and Figure~\ref{fig:opd_loss_ablation} presents the corresponding qualitative comparisons. Training with the OPD loss alone rapidly improves the student’s ability to follow instructions by transferring this capability from a stronger teacher. However, visual quality and aesthetic appeal decline compared with training under $\mathcal{L}_{\mathrm{T2I\text{-}OPD}}$ supervision defined in Eq.~\eqref{eq:training_distillation_objective}. The qualitative results also show that omitting either the VGG loss or the FM loss leads to visible structural inconsistencies in the generated images. This trade-off partly reflect the substantial distribution gap between the teacher and student, which may be harder to bridge without the perceptual supervision of the VGG loss and the training-data supervision of the flow matching loss.

\par\noindent
\begin{minipage}{\linewidth}
    \centering

    \begin{minipage}[t]{0.49\linewidth}
        \vspace{0pt}
        \centering
        \small
        \setlength{\tabcolsep}{2pt}
        \renewcommand{\arraystretch}{1.0}

        \resizebox{\linewidth}{!}{%
        \begin{tabular}{ccc|cccccc}
            \toprule
            \multicolumn{3}{c|}{\textbf{Loss Terms}}
            & \multicolumn{6}{c}{\textbf{Qwen-Image-Bench}} \\
            \textbf{OPD}
            & \textbf{VGG}
            & \textbf{FM}
            & \textbf{Quality}
            & \textbf{Aesthetics}
            & \textbf{Alignment}
            & \textbf{Real. Fid.}
            & \textbf{Creat. Gen.}
            & \textbf{Overall} \\
            \midrule
            $\checkmark$ & &
            & 49.71 & 45.93 & \textbf{44.78}
            & 42.78 & 33.14 & 44.56 \\

            $\checkmark$ & $\checkmark$ &
            & 49.78 & 46.11 & 43.42
            & 43.21 & 32.39 & 44.18 \\

            $\checkmark$ & & $\checkmark$
            & 49.94 & 46.50 & 44.08
            & 43.09 & 33.75 & 44.68 \\

            $\checkmark$ & $\checkmark$ & $\checkmark$
            & \textbf{50.18}
            & \textbf{47.71}
            & 44.21
            & \textbf{43.56}
            & \textbf{33.97}
            & \textbf{45.17} \\
            \bottomrule
        \end{tabular}%
        }\par
        \vspace{3pt}

        \textbf{(a)} OPD loss ablation on Qwen-Image-Bench.
        \par
    \end{minipage}\hfill%
    \begin{minipage}[t]{0.49\linewidth}
        \vspace{0pt}
        \centering
        \small
        \setlength{\tabcolsep}{3pt}
        \renewcommand{\arraystretch}{0.98}

        \resizebox{\linewidth}{!}{%
        \begin{tabular}{c|cccccc}
            \toprule
            & \multicolumn{6}{c}{\textbf{Qwen-Image-Bench}} \\
            \textbf{Steps}
            & \textbf{Quality}
            & \textbf{Aesthetics}
            & \textbf{Alignment}
            & \textbf{Real. Fid.}
            & \textbf{Creat. Gen.}
            & \textbf{Overall} \\
            \midrule
            SFT
            & 47.56 & 45.65 & 43.28
            & 41.71 & 33.59 & 43.49 \\

            \textbf{10-15}$^{\ast}$
            & \textbf{50.18}
            & \textbf{47.71}
            & 44.21
            & \textbf{43.56}
            & \textbf{33.97}
            & \textbf{45.17} \\

            0-10
            & 49.66 & 45.89 & \textbf{44.75}
            & 42.65 & 33.61 & 44.55 \\

            5-15
            & 49.75 & 46.27 & 44.34
            & 43.42 & 32.81 & 44.58 \\

            0-20
            & 49.65 & 45.39 & 43.72
            & 42.45 & 32.63 & 44.01 \\
            \bottomrule
        \end{tabular}%
        }\par
        \vspace{3pt}

        \textbf{(b)} OPD query-step ablation on Qwen-Image-Bench. \\
        $^\ast$ marks our main setting.
        \par
    \end{minipage}
    \par

    \captionsetup{position=bottom,skip=6pt,hypcap=false}
    \captionof{table}{Ablation studies of OPD training
    settings for the generation expert.
    All models are evaluated after $8$K training iterations.
    Real.\ Fid.\ and Creat.\ Gen.\ denote Real-world Fidelity
    and Creative Generation, respectively.
    Bold indicates the best score per metric. All query-step ranges exclude the upper endpoint.}
    \label{tab:opd_loss_ablation}
    \label{tab:step_range_results}
\end{minipage}
\par

\subsubsection{Query Steps in OPD}
\label{OPD_Abalation}

We investigate how the query-step range affects generation-expert refinement.
We compare four variants with query-step ranges of $0$-$10$, $5$-$15$, $10$-$15$, and $0$-$20$.
All query-step ranges exclude the upper endpoint.
Each variant is trained for $8$K iterations with the CFG scale fixed at $7.5$ for both teacher and student.
We report evaluation results on Qwen-Image-Bench in Table~\ref{tab:step_range_results},
sampling queries in steps $10$-$15$ yields the highest overall score.
As illustrated in Figure~\ref{fig:opd_query_ablation}, earlier-step supervision produces more pronounced structural inconsistencies and stylistic deviations from the SFT model than the $10$-$15$ setting.
One possible reason is that early-step supervision induces a more pronounced distributional shift toward the teacher, while the distributional discrepancies between the two models limit the student's ability to accommodate this shift.
Restricting supervision to steps $10$-$15$ provides a better balance between structural refinement, aesthetic improvement, and preservation of the student's learned generative priors.

\subsubsection{Task-Specialized Post-Training}
We further evaluate task-specialized post-training by comparing OPD and RL for both generation and editing expert optimization.
In addition to our generation expert trained through OPD and editing expert trained through RL, we train a generation expert using RL and an editing expert using OPD for comparison.
We compare the RL-trained and OPD-trained experts with our unified student on image generation and editing benchmarks in Table~\ref{tab:teacher_student_comparison}.
The RL-trained generation expert scores higher on DPG-Bench, which assesses dense prompt following. The OPD-trained expert achieves a higher score on Qwen-Image-Bench, which evaluates visual quality and aesthetics alongside text--image alignment and other capabilities.
As shown in Figure~\ref{fig:rl-opd}, the OPD-trained expert produces images with more coherent structures and higher visual quality, suggesting that RL improve prompt alignment but harm perceptual fidelity.
For image editing, the RL-trained expert exhibits stronger instruction adherence than the OPD-trained expert.
As illustrated in Figure~\ref{fig:rl-opd}, the RL-trained expert follows editing instructions more reliably than the OPD-trained expert, which often fails to respond to the instructions.
We therefore adopt task-specific optimization strategies, \ie, OPD for generation and RL for editing, and consolidate the resulting experts through multi-teacher OPD.
As shown in Table~\ref{tab:teacher_student_comparison}, the unified student combines generation and editing capabilities within a single compact model.


\par
\addvspace{0.6\baselineskip}
\noindent
\begin{minipage}{\linewidth}
    \centering
    \captionsetup{type=table,position=bottom}
    \captionsetup[subtable]{position=bottom,skip=3pt}
    \small
    \setlength{\tabcolsep}{2pt}
    \renewcommand{\arraystretch}{1.0}

    \begin{subtable}[t]{0.49\linewidth}
        \vspace{0pt}
        \centering
        \resizebox{\linewidth}{!}{%
            \begin{tabular}{l|cccccc}
                \toprule
                \textbf{Model}
                & \textbf{GenEval}$\uparrow$
                & \textbf{DPG}$\uparrow$
                & \textbf{Qwen}$\uparrow$
                & \textbf{GEdit}$\uparrow$
                & \textbf{ImgEdit}$\uparrow$
                & \textbf{RedBench}$\uparrow$ \\
                \midrule
                RL-Optimized Expert
                & 0.76 & 86.7 & 44.0 & 7.36 & 4.12 & 3.27 \\
                OPD-Distilled Expert
                & 0.77 & 85.7 & 46.1 & 6.87 & 4.03 & 3.32 \\
                Unified Student
                & 0.75 & 85.1 & 46.0 & 7.40 & 4.05 & 3.29 \\
                \bottomrule
            \end{tabular}%
        }
        \caption{Task-specialized post-training.}
        \label{tab:teacher_student_comparison}
    \end{subtable}\hfill%
    \begin{subtable}[t]{0.49\linewidth}
        \vspace{0pt}
        \centering
        \resizebox{\linewidth}{!}{%
            \begin{tabular}{l|cccccc}
                \toprule
                \textbf{Method}
                & \textbf{GenEval}$\uparrow$
                & \textbf{DPG}$\uparrow$
                & \textbf{Qwen}$\uparrow$
                & \textbf{GEdit}$\uparrow$
                & \textbf{ImgEdit}$\uparrow$
                & \textbf{RedBench}$\uparrow$ \\
                \midrule
                Base Model
                & 0.75 & 85.1 & 46.0 & 7.40 & 4.05 & 3.29 \\
                Direct DMD2
                & 0.71 & 84.9 & 43.2 & 6.93 & 3.71 & 3.19 \\
                OPD Distillation
                & 0.69 & 83.7 & 44.1 & 7.45 & 4.06 & 3.41 \\
                Two-stage Distillation
                & 0.72 & 86.4 & 44.4 & 7.26 & 3.83 & 3.21 \\
                \bottomrule
            \end{tabular}%
        }
        \caption{Two-stage step distillation.}
        \label{tab:distillation_comparison}
    \end{subtable}
    \par

    \captionsetup{skip=6pt}
    \caption{Ablation of task-specialized post-training and step distillation. (a) We compare the RL- and OPD-trained experts with the unified student trained via task-specialized multi-teacher OPD. (b) We initialize the DMD2 student from the four-step model obtained by on-policy step distillation in the two-stage setting and from the base model in the direct DMD2 setting.}
    \label{tab:post_training_distillation_ablation}
\end{minipage}
\par

\subsubsection{Two-stage Step Distillation}
\label{sec:distillation}
\begin{figure*}[t]
    \centering
    \includegraphics[width=\textwidth]{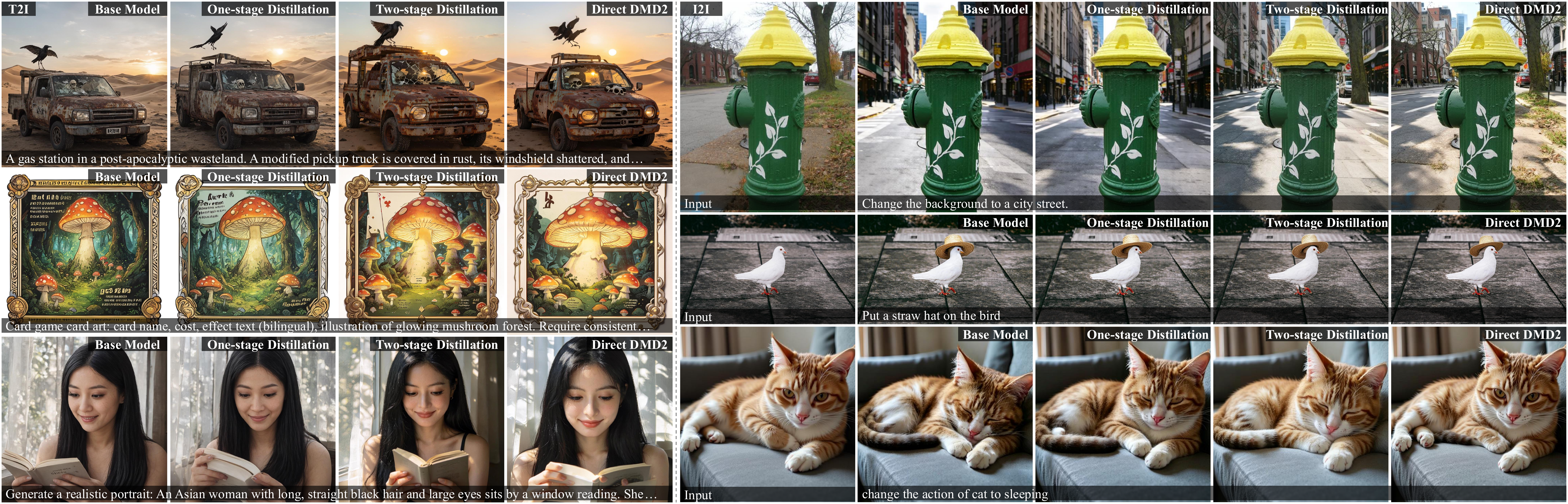}
    \caption{Qualitative comparison of distillation strategies for text-to-image generation (left) and image editing (right).}
    \label{fig:dmd_ablation}
\end{figure*}

Initialized from the 20-step base model, we compare our two-stage strategy with two single-stage baselines, one applying DMD2 directly and the other using on-policy step distillation.
As shown in Table~\ref{tab:distillation_comparison}, applying DMD2 directly to the base model lowers scores on all benchmarks.
Figure~\ref{fig:dmd_ablation} further illustrates the degradation in editing capabilities, including poor adherence to editing instructions, incomplete object insertions, and incorrect object placement.
Although the OPD-distilled model achieves the highest scores on all three editing benchmarks, some local details remain unnatural even when the model captures the main intent of the edit.
For example, Figure~\ref{fig:dmd_ablation} shows the edited city street contains an abruptly truncated tree trunk, and the sleeping cat has unnaturally shaped eyelids.
For text-to-image generation, the OPD-distilled model also produces images with less fine-grained detail.
We therefore refine the four-step OPD student with DMD2, which restores fine detail and improves visual quality.
After DMD2 refinement, the two-stage model produces higher-quality images with finer detail (Figure~\ref{fig:dmd_ablation}), outperforms the OPD-distilled model on all three text-to-image benchmarks, and surpasses direct DMD2 on all three editing benchmarks.
These results suggest that on-policy step distillation helps the few-step student retain its editing capabilities during subsequent DMD2 refinement, which restores fine detail in generated images.

\clearpage

\subsection{On-Device Deployment}

\begin{figure*}[t]
    \centering
    \includegraphics[width=\textwidth]{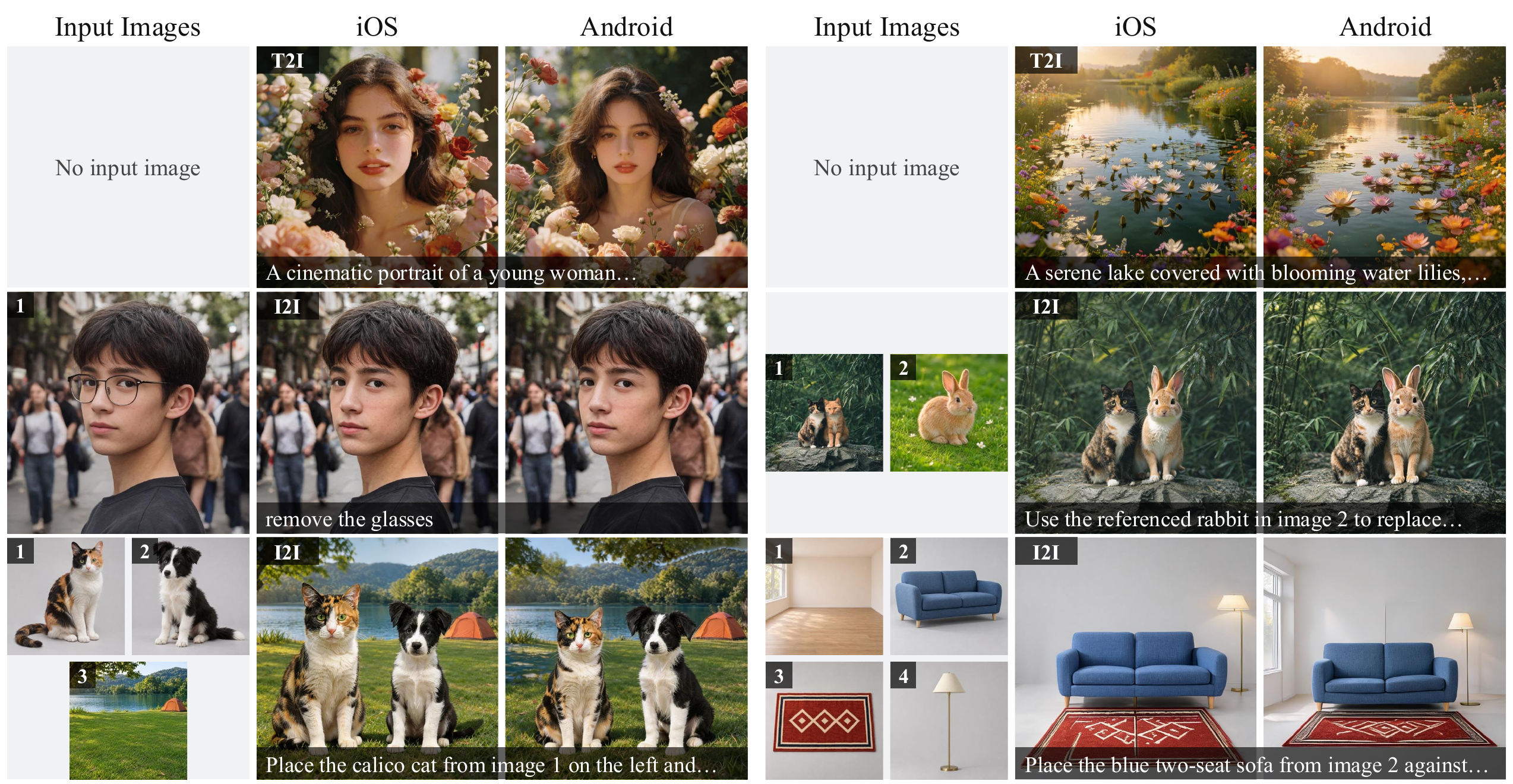}
    \caption{On-device text-to-image generation and image editing results from the iPhone 17 Pro (iOS) and Xiaomi 15 Pro (Android).}
    \label{fig:mobile_results}
\end{figure*}

\subsubsection{Evaluation of Deployment Precision Configurations}
\begin{table*}[t]
\centering
\caption{
Precision ablations on Apple M2 with Core ML ALL. All configurations use an FP16 VAE.
FP16 modules and FP32 modules identify components computed at higher precision than the respective base precision.
Linear-attn. core denotes feature mapping, RoPE, matrix multiplications and output normalization in linear attention.
proj. denotes the projection layer.
MAE is the RGB mean absolute error relative to the reference image.
$-$ denotes failed deployment.
}
\label{tab:precision_ablation}

\small
\setlength{\tabcolsep}{6pt}
\renewcommand{\arraystretch}{0.98}
\setlength{\aboverulesep}{1.5pt}
\setlength{\belowrulesep}{1.5pt}
\setlength{\cmidrulesep}{0pt}

\begin{tabularx}{\textwidth}{@{}
    ll
    >{\centering\arraybackslash}X
    l
    >{\centering\arraybackslash}X
    rrrr
@{}}
\toprule
\multirow{2}{*}{Config.}
& \multicolumn{2}{c}{Text encoder}
& \multicolumn{2}{c}{DiT}
& \multirow{2}{*}{\shortstack{Size\\(MiB)$\downarrow$}}
& \multirow{2}{*}{\shortstack{E2E\\(s)$\downarrow$}}
& \multirow{2}{*}{\shortstack{Peak mem.\\(MiB)$\downarrow$}}
& \multirow{2}{*}{\shortstack{MAE\\(\%)$\downarrow$}} \\
\cmidrule(lr){2-3}
\cmidrule(lr){4-5}
& Precision & FP16 modules
& Precision & FP32 modules
& & & & \\
\midrule

Reference
& FP16 & All
& FP32 & All
& 2934.80 & 3.392 & 4543.45 & 0.00 \\

\addlinespace[1pt]
\multicolumn{9}{@{}l}{\textit{DiT precision}} \\
1 & FP16 & All
  & FP16 & --
  & 2196.23 & 1.964 & 2922.58 & 12.95 \\
2 & FP16 & All
  & FP16 & Linear-attn. core
  & 2196.35 & 2.416 & 3338.84 & 1.75 \\
3 & FP16 & All
  & W8A16 & Linear-attn. core
  & 1828.20 & 2.410 & 3872.44 & 2.47 \\
4 & FP16 & All
  & W8A8 & Linear-attn. core
  & 1828.67 & -- & -- & -- \\

\midrule
\multicolumn{9}{@{}l}{\textit{Text encoder quantization}} \\
5 & MLX4 & --
  & FP16 & Linear-attn. core
  & 1165.65 & 2.496 & 2195.13 & 14.07 \\
6 & MLX4 & --
  & W8A16 & Linear-attn. core
  & 797.49 & 2.057 & 2913.95 & 13.83 \\

\midrule
\multicolumn{9}{@{}l}{\textit{Selective FP16 retention}} \\
7 & MLX4 & Embedding
  & W8A16 & Linear-attn. core
  & 1146.09 & 1.984 & 3253.87 & 16.28 \\
8 & MLX4 & MLP proj.
  & W8A16 & Linear-attn. core
  & 1159.72 & 2.099 & 3460.30 & 11.31 \\
9 & MLX4 & Attn. proj.
  & W8A16 & Linear-attn. core
  & 1117.39 & 2.016 & 3187.74 & 6.17 \\
\rowcolor{gray!12}
\textbf{10} & MLX4 & Attn. proj.
  & FP16 & Linear-attn. core
  & 1485.55 & 2.190 & 2480.68 & 6.24 \\

\bottomrule
\end{tabularx}
\end{table*}
\begin{figure}[t]
    \centering
    \begin{subfigure}[t]{0.5425\linewidth}
        \vspace{0pt}
        \centering
        \includegraphics[width=\linewidth]
            {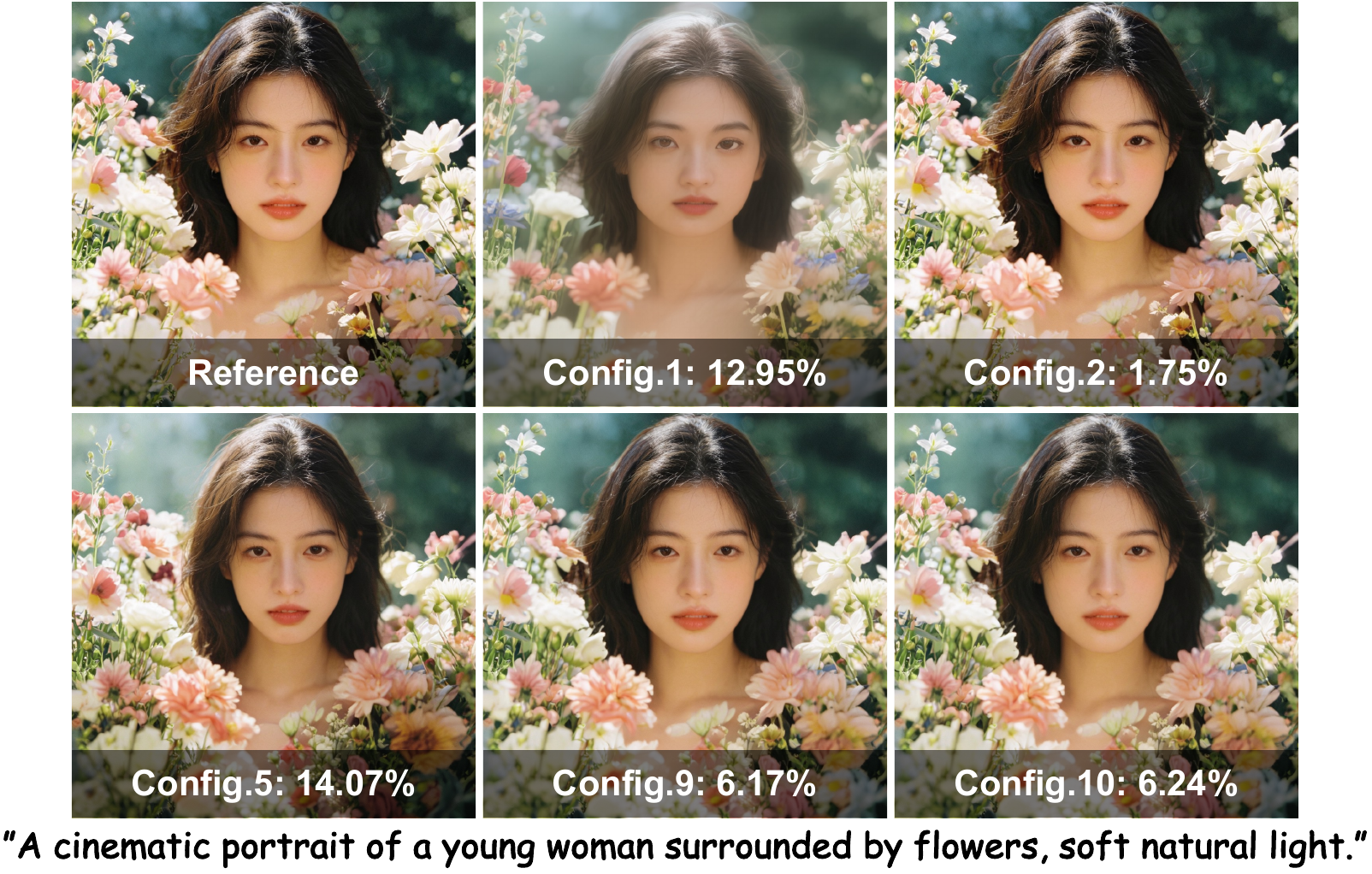}
        \caption{Deployment precision configurations.}
        \label{fig:precision_comparison}
    \end{subfigure}
    \hfill
    \begin{subfigure}[t]{0.4375\linewidth}
        \vspace{0pt}
        \centering
        \includegraphics[width=\linewidth]{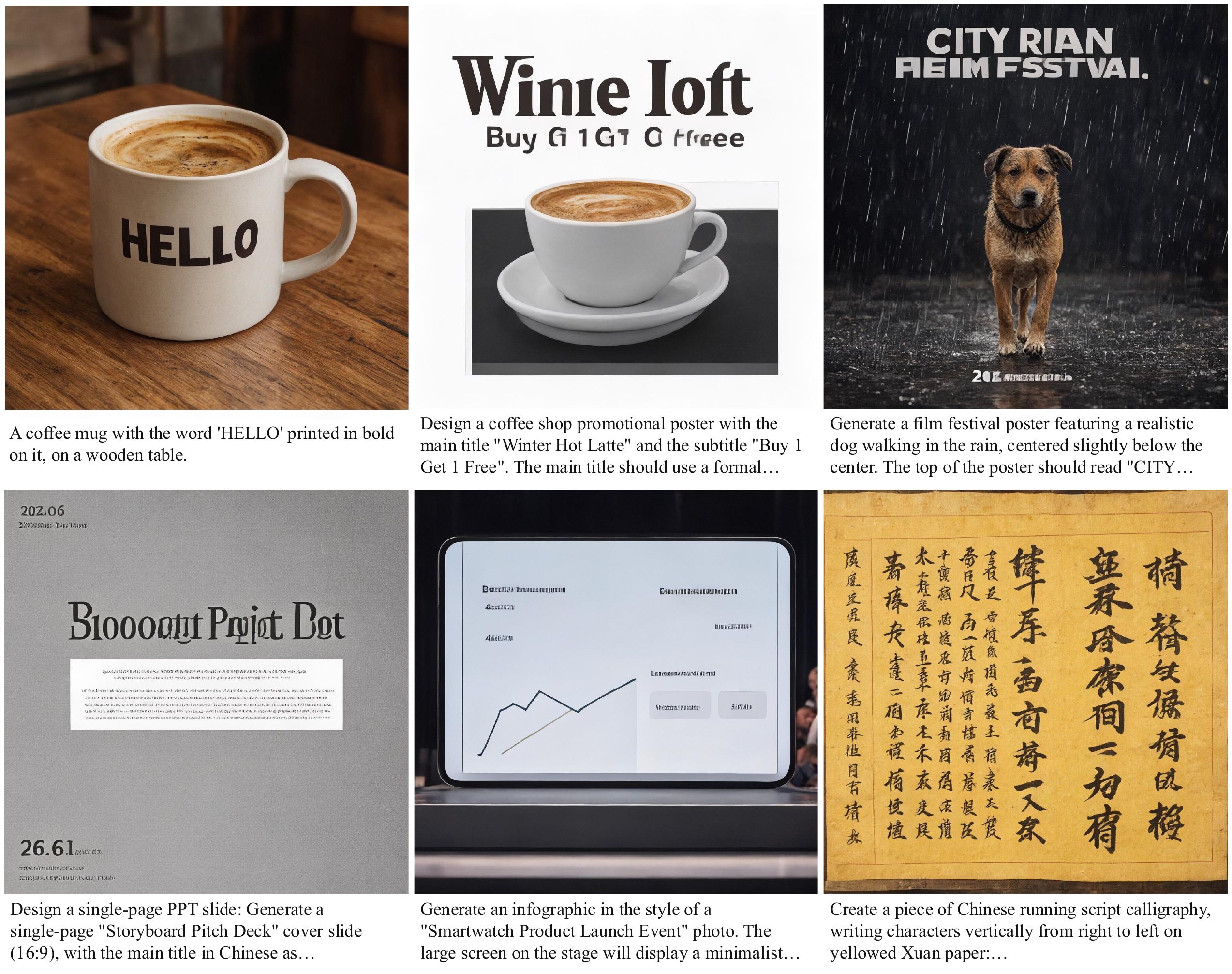}
        \caption{Text rendering limitations.}
        \label{fig:text_rendering_limitations}
    \end{subfigure}

    \caption{
    (a) Visual comparison of deployment precision configurations
    using the same prompt and seed. RGB nMAE is measured relative
    to the reference image, and configuration IDs correspond to
    Table~\ref{tab:precision_ablation}.
    (b) Examples of text rendering limitations on Qwen-Image-Bench.
    }
    \label{fig:precision_and_limitations}
\end{figure}
We first evaluate deployment precision configurations on an Apple M2 computer using Core ML ALL (Table~\ref{tab:precision_ablation}). 
All text-to-image experiments use seed 2024 and the same prompt.
Following MoI-Bench~\cite{feng2026moi}, we report model size, end-to-end latency, and peak memory, together with RGB normalized mean absolute error (nMAE) relative to the reference image.
Model size includes the text encoder, DiT, decoder, and required configuration files. 
End-to-end latency covers prompt processing through in-memory PNG encoding, excluding model loading, compilation, warmup, and file writing.
We perform one warmup run followed by three measurement runs, reporting mean latency and the mean of per-run peak physical footprints.

As shown in Figure~\ref{fig:precision_comparison}, using FP16 throughout the DiT produces facial smoothing and distortion, with an RGB nMAE of 12.95\% (Config.~1).
Retaining FP32 computation in the linear-attention core reduces this error to 1.75\% (Config.~2).
With the DiT fixed at W8A16 and its linear-attention core in FP32, 4-bit text-encoder quantization yields an nMAE of 13.83\% (Config.~6).
Restoring the attention projections to FP16 reduces nMAE to 6.17\% (Config.~9), a 55.4\% relative reduction, while increasing peak memory by 9.4\% with similar latency.
Config.~10 combines these FP16 attention projections with an FP16 DiT and an FP32 linear-attention core.
It achieves a similar nMAE of 6.24\% with lower peak memory than Config.~9 (2480.68 versus 3187.74 MiB), at an end-to-end latency of 2.190~s.
We therefore select Config.~10 for iOS deployment, as mentioned in the method section.

\subsubsection{Deployment Results on iOS and Android}

\begin{table*}[t]
    \centering
    \caption{Four-step inference at $1024\times1024$
    resolution on iPhone 17 Pro and Xiaomi 15 Pro.
    Latency is in seconds and peak memory is in MiB.
    I2I ($n$ refs.) denotes editing with $n$ input images.
    E2E denotes end-to-end latency (s).}
    \label{tab:latency_breakdown}

    \small
    \setlength{\tabcolsep}{4pt}
    \renewcommand{\arraystretch}{0.95}
    \setlength{\aboverulesep}{1.5pt}
    \setlength{\belowrulesep}{1.5pt}

    \begin{tabularx}{\textwidth}{@{}
        l
        *{5}{>{\centering\arraybackslash}X}
        c|c
    @{}}
        \toprule
        Task
        & Text encoder
        & VAE encoder
        & DiT (4 steps)
        & DiT (per step)
        & VAE decoder
        & Peak mem.
        & E2E \\
        \midrule

        \multicolumn{8}{@{}l}{\textit{iPhone 17 Pro}} \\
        T2I
        & 0.045 & --    & 0.953 & 0.238 & 0.277
        & 1791.0 & 1.926 \\
        I2I (1 ref.)
        & 0.054 & 0.139 & 1.624 & 0.406 & 0.281
        & 2458.0 & 2.782 \\
        I2I (2 refs.)
        & 0.057 & 0.241 & 2.410 & 0.603 & 0.280
        & 2507.0 & 3.685 \\
        I2I (3 refs.)
        & 0.064 & 0.380 & 3.250 & 0.813 & 0.304
        & 2615.0 & 4.771 \\
        I2I (4 refs.)
        & 0.110 & 0.579 & 4.371 & 1.093 & 0.173
        & 2859.0 & 5.333 \\

        \midrule[0.6pt]
        \multicolumn{8}{@{}l}{\textit{Xiaomi 15 Pro}} \\
        T2I
        & 0.362 & --    & 1.558  & 0.389  & 0.133
        & 1385.3 & 2.069 \\
        I2I (1 ref.)
        & 0.547 & 0.051 & 6.142  & 1.535  & 0.078
        & 1440.3 & 6.866 \\
        I2I (2 refs.)
        & 0.597 & 0.108 & 9.827  & 2.456  & 0.057
        & 1455.3 & 10.659 \\
        I2I (3 refs.)
        & 0.696 & 0.171 & 30.643 & 7.660  & 0.077
        & 1437.9 & 31.695 \\
        I2I (4 refs.)
        & 1.500 & 0.239 & 43.048 & 10.760 & 0.077
        & 1502.5 & 44.975 \\
        \bottomrule
    \end{tabularx}
\end{table*}

As shown in Table~\ref{tab:latency_breakdown}, DreamLite2 generates $1024\times1024$ images in about two seconds on both the iPhone 17 Pro and the Xiaomi 15 Pro.
On the iPhone, even editing with four reference images takes under six seconds. 
The on-device samples in Fig.~\ref{fig:mobile_results} demonstrate high visual fidelity.
On Android, each additional reference image lengthens the visual token sequence processed by the DiT and leads to a sharp increase in latency, highlighting the need for further optimization of DiT inference for multi-image editing on Android.
The higher measured peak memory on iOS may partly stem from differences in intermediate precision and runtime buffer management.
Specifically, iOS retains FP32 computation in the linear-attention core and normalization statistics, whereas the Android DiT is exported as an FP16 graph.
Peak memory is reported as the mean of per-run sampled peaks, using physical footprint on iOS and process PSS on Android.
These platform-specific metrics characterize the memory usage of the respective deployment implementations.
Future work will explore attention-kernel optimization, operator fusion, and buffer reuse to further reduce inference latency and peak memory usage.

%% file: sec/6_con.tex
\section{Limitations}
Accurate text rendering remains a major limitation of our current model. The model can render short, simple words such as ``Hello''. It struggles to reproduce the exact wording of longer phrases, especially in layouts with multiple text regions or stylized typography. As shown by the Qwen-Image-Bench examples in Figure~\ref{fig:text_rendering_limitations}, the generated images often capture the requested subject and overall layout. The embedded text can still contain missing, substituted, or malformed characters.

Our mobile model currently focuses on portrait generation and local image editing. These applications place particular emphasis on natural facial appearance, precise execution of the requested edits, and preservation of surrounding image content. In future work, we will explore ways to improve DreamLite2’s text rendering, with a focus on accuracy and legibility in longer phrases and complex layouts.

\section{Conclusion}
We presented DreamLite2, a unified on-device model for text-to-image generation and instruction-guided single- and multi-image editing.
Its 0.39B-parameter hybrid DiT backbone combines lightweight spatial compression with full and linear attention for efficient visual-token processing.
Progressive multi-task pretraining and task-specialized post-training develop complementary generation and editing experts, whose capabilities are consolidated through multi-teacher OPD.
Two-stage step distillation further enables high-quality four-step generation and editing at \(1024_{\mathrm{px}}\) under 3 seconds on an iPhone~17 Pro.
Experiments demonstrate competitive performance relative to larger server-side models, highlighting the feasibility of versatile, high-quality image generation and editing.